\documentclass{article}

\usepackage[final,dblblindworkshop]{neurips_2026}
\workshoptitle{Interpretability as a Science}

\usepackage[utf8]{inputenc}
\usepackage[T1]{fontenc}
\usepackage{amsmath,amssymb,mathtools}
\usepackage{graphicx}
\usepackage{booktabs}
\usepackage{microtype}
\usepackage{xcolor}
\usepackage{algorithm}
\usepackage{algpseudocode}
\usepackage{placeins}
\usepackage{multirow}
\usepackage{xurl}
\usepackage[hidelinks]{hyperref}
\usepackage{url}

\title{Espalier: Sparse Causal Interfaces from Joint First-Order Geometry}
\author{%
  August Willoughby\\
  Macquarie University\\
  \texttt{august.willoughby@students.mq.edu.au}
}

\begin{document}
\maketitle

\begin{abstract}
Circuit discovery is conventionally evaluated by whether an ablated
subgraph reproduces a behaviour on its own. Yet the machinery used to find
circuits, including activation patching and its gradient-based
approximations, measures something else: whether a retained set transmits a
specified counterfactual change. We
formalise transmission as a finite direct-mediation defect. \textsc{Espalier}
scores sparse interfaces with the first-order limit of this defect, using the
joint geometry of promptwise contribution vectors. On GPT-2 Small IOI and
Acronym Prediction, \textsc{Espalier} has lower held-out direct-mediation
point estimates than EAP, EAP-IG and AtP* in all $14$ matched task--budget
cells and than AtP in $13/14$, with one identical-selection tie. The
primary assay measures the target underlying Espalier's selection
objective. Results on aggregate model distance are more mixed. Holding the
contribution matrix and search fixed, retaining cross-candidate terms lowers
held-out defect at $8/8$ IOI and $8/9$ Acronym budgets.
The surrogate ranks finite defect across broad fixed-cardinality swap clouds
($\rho\geq0.988$ with anchors excluded). Among eight single-swap interfaces per
task, $27$ of $28$ pair orderings agree, but even these interfaces span
$3.5$--$4.0\times$ in calibration defect, leaving resolution of near ties open.
Under IOI standalone mean ablation, Espalier ranks fifth of five selectors.
Which criterion a discovery method should optimise, and which reference
distribution operationalises it, is an empirical commitment rather than a
definitional one.
\end{abstract}

\section{Introduction}
\label{sec:introduction}

A foundational problem in Mechanistic Interpretability is finding sparse causal abstractions of model behaviour \citep{geiger2025causal,sharkey2025openproblems}. Although a model is almost exhaustively specified at the level of implementation, this description is not itself a useful explanation. The goal is therefore to identify smaller representations that preserve the causal structure relevant to a behaviour of interest; in many well-studied cases, such explanations appear to be sparse \citep{wang2023ioi,garciacarrasco2024acronyms}.

Activation patching \citep{wang2023ioi,kramar2024atpstar,geiger2025causal} uses counterfactual intervention to identify causally relevant activations. Given a \emph{clean} input that elicits a behaviour and a corresponding \emph{corrupted} input in which it is disrupted, an internal activation is replaced between runs and the resulting change in output is measured. This provides a direct test of causal mediation. However, repeated interventions grow prohibitively expensive for modern LLMs \citep{kramar2024atpstar,syed2024eap}. Scalable methods such as EAP \citep{syed2024eap}, EAP-IG \citep{hanna2024eapig}, AtP \citep{nanda2023atp}, and AtP* \citep{kramar2024atpstar} therefore replace repeated interventions with reusable gradient-based estimates of component effects, which can then guide circuit selection.

Our work is positioned around answering the following questions:

\paragraph{What should a sparse causal abstraction preserve?} We see at least two
good answers to this question. The first is that the retained components should \textit{reconstruct the state}: with the surrounding computation ablated or replaced by a reference distribution, the retained set should produce the behaviour on its own \citep{chan2022causalscrubbing}. The second is that they should \textit{preserve the change}: under a specified counterfactual, the retained set should transmit the same change in the task-relevant quantity as the full candidate set. This distinction is not new --- it recapitulates the long-standing separation between production and dependence accounts of causation \citep{hall2004} --- but it is rarely made explicit in circuit discovery, where the two are treated as proxies for a single underlying notion of faithfulness. We do not argue for one over the other; they answer different questions, and neither is intervention-independent.

Our observation is that circuit discovery often searches with one criterion and evaluates with the other. Path patching, activation patching, and their gradient-based approximations identify components through counterfactual interventions, while a common notion of circuit faithfulness asks whether the retained subgraph reproduces the behaviour when its complement is ablated \citep{hanna2024eapig,miller2024faithfulness,mueller2025mib}.

\paragraph{Where should fidelity be measured?} A second specification choice is whether fidelity is defined at the level of the \emph{average causal effect} or at the level of \emph{individual perturbations}. If recovered effects are averaged across prompts before the comparison is made, an interface may over-recover the effect on some prompts and under-recover it on others while still matching the mean effect closely \citep{wu2026circuitvariance}.  We instead take the discrepancy prompt by prompt and aggregate the errors, which asks whether the sparse interface preserves the
\textit{pattern} of causal responses across the perturbation distribution rather than only its net effect. 

\paragraph{How should effects be represented?} A circuit over $B$
candidates may be any of $2^B$ subsets. Attribution-based methods make this tractable
by reducing gradient information to a \textit{scalar attribution score} \citep{syed2024eap,hanna2024eapig} per component or edge and pruning by that ordering: in our matched head-output benchmark, EAP, EAP-IG, AtP and AtP* assign fixed scalar head scores and select the top $k$; their published implementations use somewhat different graph objects (Appendix~\ref{app:gradient-based-methods}). But once fidelity is defined over a signed promptwise response vector, a component has no context-independent scalar value: its contribution depends on the other components retained alongside it. Two components may both carry large attribution magnitude while producing oppositely directed effects across the same perturbations, so that omitting both costs far less than omitting either alone. A single context-independent scalar therefore generally does not preserve the set-dependent marginal costs induced by cross-candidate terms, making scalarisation a lossy approximation to this interface-level objective.

\paragraph{Contributions.}
We introduce \textsc{Espalier}, named after the horticultural practice of training a tree flat against a wall. Espalier discovers sparse, intervention-relative interfaces by delaying scalarisation until candidate effects have been considered jointly. It scores interfaces by an \textit{interface defect} $\delta_R(S)$, which measures the first-order discrepancy between the task-relevant effect to a receiver mediated by an interface and that mediated by the full candidate set. Our contributions are as follows:

\begin{itemize}

\item \textbf{A distinct estimand for circuit faithfulness.}
We distinguish reconstructing model behaviour under ablation \citep{conmy2023acdc,mueller2025mib} from preserving the change induced by a specified counterfactual, and formalise the latter promptwise as the finite direct-mediation defect $M_R(S,\alpha)$. The distinction is empirical: across $80$ prospectively frozen fixed-cardinality interfaces per task the two criteria reorder $41.6\%$ (IOI) and $14.1\%$ (Acronyms) of interface pairs, and on IOI the size of the disagreement is itself a function of the mean-ablation reference (Appendix~\ref{app:mean-ablation}).

\item \textbf{A predictive first-order surrogate.}
We derive the interface defect $\delta_R(S)$ as the intervention-scale-free
first-order limit of $M_R(S,\alpha)$. Across frozen fixed-cardinality swap
populations spanning broad defect ranges, $\delta_R$ ranks held-out full-scale
defect at $\rho\geq0.988$ with the selector anchors excluded.

\item \textbf{Improved selection under the specified estimand.}
Across seven matched head budgets on each of two GPT-2 Small tasks,
\textsc{Espalier} has lower held-out finite direct-mediation point estimates
than EAP, EAP-IG, and AtP* in $14/14$ task--budget cells and than AtP in $13/14$,
with one tie. Results on aggregate model distance \citep{mueller2025mib} are
more mixed.

\item \textbf{Joint geometry improves sparse selection.}
Holding the contribution matrix and search procedure fixed, retaining
cross-candidate terms lowers held-out defect at $8/8$ IOI and $8/9$ Acronym budgets,
showing that selection benefits from how candidate effects combine rather than from
their individual magnitudes alone.

\end{itemize}

\section{Espalier}
\label{sec:method}

We first specify the causal quantity a sparse interface is required to preserve
(Section~\ref{sec:estimand}), without reference to any particular discovery method.
This quantity is expensive to evaluate over many candidate subsets; to this end we
derive Espalier as a locally computable surrogate for it (Sections~\ref{sec:first_order}
and~\ref{sec:interface_defect}). 

\subsection{The estimand: finite direct-mediation defect}
\label{sec:estimand}

\paragraph{Intervention semantics.} Fix a downstream receiver $R$ and let
$\mathcal{B}_R$ denote the eligible upstream attention heads. Let $G_{i,R}$ be the
scalar task score read from $R$ on prompt $i$. All heads in $\mathcal{B}_R$ begin at
their corrupted activations; an interface $S \subseteq \mathcal{B}_R$ is realised by
restoring exactly the heads in $S$ to their clean activations. The remaining
computation proceeds under the \emph{frozen direct path} \citep{goldowskydill2023pathpatching,wang2023ioi}: eligible attention-head
outputs not in $S$ are held at their corrupted values, while residual additions,
MLPs, and layer normalisation recompute normally. Writing
$v_{ib} = h^{\mathrm{clean}}_{ib} - h^{\mathrm{corrupt}}_{ib}$ and $P_S$ for the
blockwise gate retaining $S$, the effect transmitted at scale $\alpha$ is
\begin{equation}
    \Delta^{S}_{i,R}(\alpha)
    =
    G_{i,R}\!\left(F^{\mathrm{dir}}_{i,R}\!\left(h^{\mathrm{corrupt}}_{i,\mathcal{B}_R} + \alpha P_S v_i\right)\right)
    -
    G_{i,R}\!\left(F^{\mathrm{dir}}_{i,R}\!\left(h^{\mathrm{corrupt}}_{i,\mathcal{B}_R}\right)\right),
    \label{eq:finite_effect}
\end{equation}
with $\Delta^{\mathrm{full}}_{i,R}(\alpha)$ the corresponding effect when every
eligible head is restored. At $\alpha = 1$ this is exactly the activation-patching
contrast of \citet{wang2023ioi}, evaluated at the granularity of a set rather than a single
component.

\paragraph{Finite direct-mediation defect.} A sparse interface is faithful to this intervention
insofar as it reproduces the promptwise vector of effects induced by the complete
one. We therefore define the \emph{finite direct-mediation defect}
\begin{equation}
    M_R(S,\alpha)
    =
    \sqrt{\tfrac{
        \sum_i \bigl(\Delta^{\mathrm{full}}_{i,R}(\alpha) - \Delta^{S}_{i,R}(\alpha)\bigr)^2
    }{
        \sum_i \bigl(\Delta^{\mathrm{full}}_{i,R}(\alpha)\bigr)^2 + \alpha^2\epsilon
    }} .
    \label{eq:finite_mediation}
\end{equation}
$M_R(S,1) = 0$ means $S$ reproduces the complete interface's mediated effect on every
evaluated prompt, up to the common normalisation. Comparing before aggregating is the
stronger requirement discussed in Section~\ref{sec:introduction}: an interface that
over-recovers on some prompts and under-recovers on others can match an aggregate
recovered-effect ratio while reproducing no prompt faithfully.

$M_R$ is not a standard circuit metric: metrics here are largely unstandardised
\citep{mueller2025mib,miller2024faithfulness}, and the prevailing convention asks whether an ablated
subgraph recovers the full model's task performance, which \citet{mueller2025mib} formalises
as faithfulness. $M_R$ measures the second criterion of Section~\ref{sec:introduction} instead --- preservation of the mediated change --- and three of its properties are independent of \textsc{Espalier}. It is fixed by the task, the contrast, and the intervention semantics alone:
Equations~\eqref{eq:finite_effect}--\eqref{eq:finite_mediation} follow without
reference to any scoring function or search procedure. It scores interfaces by the activation-patching effects EAP, EAP-IG, AtP and
AtP\textsuperscript{*} approximate
\citep{syed2024eap,hanna2024eapig,nanda2023atp,kramar2024atpstar}; their frozen
conventions differ in direction, basepoint, scalarisation and prompt weighting
(Appendix~\ref{app:gradient-based-methods}), so what they share is not one
estimator but this assay, applied alike to every final membership. And it is a measurement rather than a score: computing it requires the
finite interventions it is defined over, so no method can search on it, which is
precisely why a surrogate is needed. We therefore treat $M_R$ as measuring
\emph{direct-mediation fidelity} under a specified intervention, not
intervention-independent circuit quality --- as Section~\ref{sec:discussion}
confirms, where the same frozen interfaces reorder under standalone mean ablation.

\subsection{Contribution matrix}
\label{sec:first_order}

Optimising $M_R$ directly is infeasible. A circuit over $B$ candidates admits $2^B$
subsets, and each evaluation of $M_R(S,1)$ requires a fresh forward pass per prompt,
forfeiting exactly the amortisation that makes attribution-based discovery practical.
We therefore seek a quantity computable from cached local information that orders
interfaces the way $M_R$ does.

Differentiating Equation~\eqref{eq:finite_effect} at the corrupted basepoint gives
a natural candidate. Let $r_{ib}$ denote the task sensitivity at $R$ pulled back to
head $b$ through the frozen direct path; morally, $r_{ib}$ says which changes to head
$b$ matter downstream for the task at $R$. The first-order contribution of head $b$
on prompt $i$ is
\begin{equation}
    c_{ib} = \langle r_{ib}, v_{ib}\rangle ,
    \label{eq:contribution}
\end{equation}
which is the familiar gradient-times-displacement quantity underlying AtP, AtP*, EAP, and
EAP-IG \citep{nanda2023atp,kramar2024atpstar,syed2024eap,hanna2024eapig}. Those methods aggregate $c_{ib}$ over $i$ and scalarise into one score per
head. We instead retain the full promptwise profile in a \emph{contribution matrix}
\begin{equation}
    c_b=(c_{1b},\ldots,c_{Nb})^\top,
    \qquad
    C_R=[c_b]_{b\in\mathcal{B}_R},
    \qquad
    d_R=C_R\mathbf{1},
    \label{eq:contribution_matrix}
\end{equation}
where $d_R$ is the promptwise first-order effect of the complete candidate interface.
Retaining $C_R$ rather than a vector of scores costs one number per prompt per
candidate and is what makes the interface-level surrogate below available.

\subsection{Interface defect and joint geometry}
\label{sec:interface_defect}

Retaining each candidate as a contribution vector gives a natural way to score
an entire interface. If $S\subseteq\mathcal{B}_R$ is retained, then $d_R-\sum_{b\in S}c_b$ is the promptwise first-order effect omitted by that interface. Espalier
measures its size relative to the complete candidate interface through the
\emph{interface defect}
\begin{equation}
    \delta_R(S)
    =
    \sqrt{
        \frac{
        \left\|
            d_R-\sum_{b\in S} c_b
        \right\|_2^2}
        {\|d_R\|_2^2+\epsilon}
    } .
    \label{eq:defect}
\end{equation}
$\delta_R(S)$ asks how much of the task-conditioned first-order effect is lost when only $S$ is retained. The important difference from candidatewise scalar attribution is when this aggregation occurs. Espalier first combines the promptwise contribution vectors and only then measures the residual. Since
$d_R=\sum_{b\in\mathcal{B}_R}c_b$,
\begin{equation}
\left\|
        d_R -\sum_{b\in S} c_b
    \right\|_2^2
    =
    \left\|
        \sum_{b\notin S} c_b
    \right\|_2^2
    =
    \sum_{b\notin S}\|c_b\|_2^2
    +
    2\sum_{\substack{b<b'\\b,b'\notin S}}
    \langle c_b,c_{b'}\rangle .
    \label{eq:joint_geometry}
\end{equation}
The diagonal terms measure the contribution energy of individual omitted candidates. The off-diagonal terms preserve how their effects co-vary across the perturbation distribution: omitted components can align, reinforce, or cancel. Independent scalar ranking discards precisely these cross-candidate terms \citep{syed2024eap,hanna2024eapig}. An important qualification: cross terms arise from combining first-order contribution profiles, and do not represent higher-order nonlinear interactions in the model itself.

Under the assumptions of Appendix~\ref{app:formal}, it can be shown that
\begin{equation}
    \lim_{\alpha\to 0} M_R(S,\alpha) = \delta_R(S),
    \label{eq:limit}
\end{equation}
so the interface defect is the intervention-scale-free first-order limit of the
estimand fixed in Section~\ref{sec:estimand}. The direction of derivation matters:
$\delta_R$ is obtained from $M_R$, and $M_R$ was specified without reference to
$\delta_R$.

Equation~\eqref{eq:limit} is a statement about $\alpha \to 0$ and provides no
guarantee at $\alpha = 1$. Nothing in the derivation entails that interface rankings
in the infinitesimal regime survive the full clean--corrupt displacement, and the two
quantities are not numerically equal there. Espalier selects on $\delta_R$
computed from calibration prompts; evaluation uses $M_R(S,1)$ on a disjoint held-out
set. Selection and evaluation therefore differ in the linearisation, in the
intervention scale, and in the data. Whether the surrogate is adequate is an
empirical question, tested in Section~\ref{sec:predictive}.

We further report two out-of-objective criteria that Espalier does not optimise: aggregate model distance $D(S) = |1 - f(S)|$ in the matched-budget benchmark, which discards the promptwise structure $\delta_R$ preserves, and the standalone mean-ablation assay of Section~\ref{sec:abc}, which changes both the intervention and the reference distribution it ablates to, and so changes the
intervention entirely.

\subsection{Offline search}
\label{sec:search_recursion}

For each receiver, Espalier seeks a sparse interface satisfying a local defect
budget $\tau$:
\[
    \min_{S\subseteq\mathcal{B}_R}|S|
    \qquad
    \text{subject to }
    \delta_R(S)\leq\tau .
\]
Once $C_R$ is cached, candidate subsets can be evaluated without further model forwards or VJPs. We optimise this objective offline: IOI uses feasible backward elimination \citep{conmy2023acdc}, while Acronym budgets are solved independently by fixed-$k$ beam search followed by one-swap variable-neighbourhood descent. Appendix~\ref{app:search} gives search
details and Appendix~\ref{app:recursion} the recursive extension.

\section{Results}
\label{sec:results}

\begin{figure}[t]
    \centering
    \includegraphics[width=\linewidth]
    {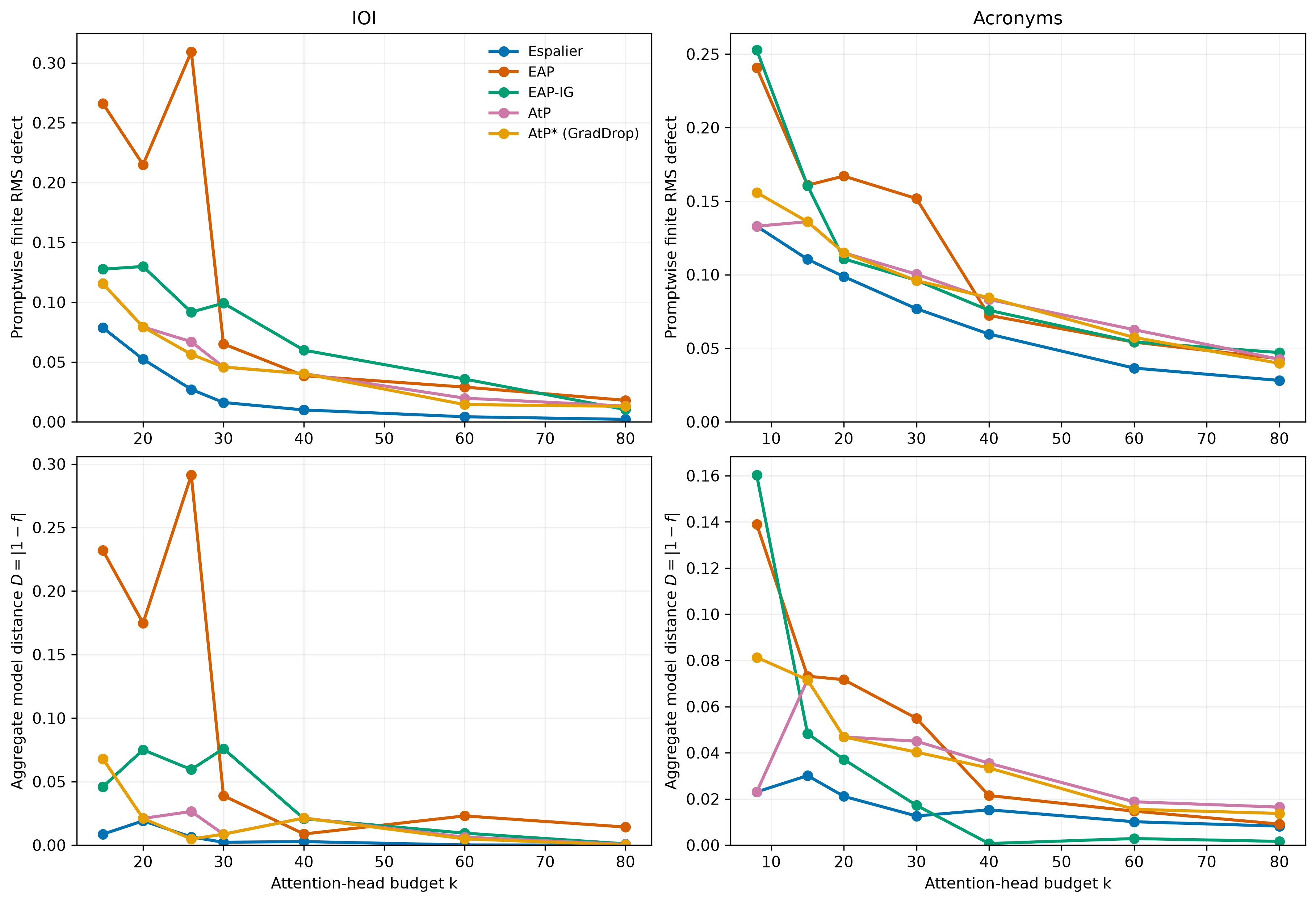}
    \caption{\textbf{Matched-budget causal fidelity on IOI and Acronyms.}
    Top: held-out promptwise finite direct-mediation RMS defect.
    Bottom: aggregate model-distance
    $D=\lvert 1-f\rvert$ computed from the same prompt-level finite
    intervention records. Lower is better throughout. AtP* denotes
    GradDrop applied at the matched head-output granularity rather than
    the full Q/K/V/O AttentionNodes variant.}
    \label{fig:matched-budget-benchmark}
\end{figure}

\paragraph{Common evaluation protocol.}
All main experiments use GPT-2 Small \citep{radford2019gpt2} on Indirect Object Identification (IOI) \citep{wang2023ioi} and three-letter Acronym Prediction \citep{garciacarrasco2024acronyms}, with all 144 attention-head outputs as the root candidate set $\mathcal{B}_R$. For each task we use 600 calibration and 600 held-out prediction rows; contribution matrices and interface selections are computed from calibration data only, and memberships are frozen before held-out causal evaluation. IOI is scored by the indirect-object versus subject logit difference, while Acronym Prediction uses the correct-letter versus strongest competing-capital logit margin at each letter position. For IOI, clean--corrupt pairs use the ABB$\leftrightarrow$BAA name-role swap \citep{wang2023ioi}; for Acronym Prediction, they use the frozen corruption mixture described in Appendix~\ref{app:experiment-protocol} \citep{garciacarrasco2024acronyms}. Unless otherwise stated, causal fidelity is evaluated at full intervention scale using the held-out finite direct-mediation defect $M_R(S,1)$: retained heads are restored from corrupt to clean activations, omitted eligible heads remain corrupt, and the downstream computation is recomputed normally. Full prompt construction, intervention semantics, hooks, tokenisation, seeds, manifests, and freeze chronology are given in Appendix~\ref{app:reconstruction}.

\subsection{Matched-budget causal fidelity}
\label{sec:benchmark}

We compare Espalier against node-level EAP \citep{syed2024eap}, EAP-IG
\citep{hanna2024eapig}, AtP \citep{nanda2023atp}, and AtP* with GradDrop
\citep{kramar2024atpstar} using the same held-out finite direct-mediation assay
for every selector (Section~\ref{sec:estimand}). The assay measures
$M_R(S,1)$, the full-scale value of the estimand underlying Espalier's
selection surrogate $\delta_R(S)$, giving Espalier an advantage through
alignment with the primary assay. The baselines use scalar proxies with
different direction, basepoint, and aggregation conventions
(Appendix~\ref{app:gradient-based-methods}). The benchmark compares complete
discovery procedures, including search. Section~\ref{sec:geometry} isolates
joint geometry by holding search fixed (Figure~\ref{fig:matched-budget-benchmark}).

We evaluate each selector at seven matched head budgets per task:
$k\in\{15,20,26,30,40,60,80\}$ for IOI and
$k\in\{8,15,20,30,40,60,80\}$ for Acronyms. The $k=26$ budget matches \citep{wang2023ioi}; its membership was already fixed on the frozen IOI deletion path.
The primary metric is held-out $M_R(S,1)$
(Equation~\eqref{eq:finite_mediation}); the secondary is \emph{aggregate model
distance} $D(S)=\lvert 1-f(S)\rvert$, for $f(S)$ the fraction of the aggregate
mediated effect recovered by $S$
\citep{mueller2025mib,miller2024faithfulness}.
$D$ discards the promptwise structure $M_R$ preserves, and so serves as an
out-of-objective check. All five selectors shared the 144-head candidate universe and calibration prompts. AtP and AtP* were added as a post-hoc baseline extension after the parent Espalier/EAP/EAP-IG benchmark; their definitions and memberships were nevertheless frozen before their own held-out evaluation. Intervals use 2,000 paired bootstrap resamples over the 600 held-out prompts for IOI and over the 200 held-out Acronym base examples as clusters, retaining all three letter-position rows within each resampled example.

\paragraph{Matched-budget direct-mediation defect.}
Across the 14 task--budget cells
(Figure~\ref{fig:matched-budget-benchmark}, top), Espalier has lower held-out
defect point estimates than EAP, EAP-IG, and AtP* in 14/14 and than AtP in
13/14, with identical selections at Acronyms $k=8$. Budgets within a task
share one held-out population, so the paired intervals carry the inferential
weight. The separation is concentrated in the sparse regime: at IOI $k=15$ Espalier attains $M_R(S,1)=0.0786$ against $0.1155$ for the nearest baselines, AtP and AtP\textsuperscript{*} (paired difference $0.0369$, 95\% CI $[0.0303,0.0437]$). All four paired intervals exclude zero; per-selector values and contrasts are in Table~\ref{tab:matched-budget-exact}.

The out-of-objective comparison on $D$ is more mixed
(Figure~\ref{fig:matched-budget-benchmark}, bottom). On IOI, Espalier has lower
point estimates than EAP, EAP-IG, and AtP at all seven budgets and than AtP*
at six. On Acronyms, it is lower than EAP and AtP* at all seven and than AtP
at six, tying at $k=8$. EAP-IG has lower point estimates on Acronyms at
$k=40,60,80$. On IOI, paired intervals against AtP at $k=20,80$ and against
AtP* at $k=20,26,80$ include zero. These include AtP*'s lower point estimate
at $k=26$ (Appendix~\ref{app:matched-budget}). The matched-budget advantage
is strongest for the promptwise criterion used to derive the selection objective.

Because AtP and AtP* are ordinarily specified in a noising direction while our assay restores from corrupt into clean, we repeated both direction-matched: Espalier kept the lower point estimate in all 14 cells, with paired intervals
favouring it in 13/14 (Appendix~\ref{app:matched-budget}). 

On the same IOI held-out set, Espalier-26 attains $M_R=0.0271$ versus $0.0857$ for Wang-26 (difference $0.0586$, 95\% CI $[0.0541,0.0629]$), despite sharing 17/26 heads \citep{wang2023ioi}. Appendix~\ref{app:circuit-comparison} shows that published-circuit overlap does not itself track direct-mediation fidelity.

The gap is thus not an artefact of vanilla EAP's weaknesses, persisting against
integrated gradients, distributional AtP, GradDrop, and a direction-matched
reimplementation of the last two. Which of the two differences between Espalier
and these baselines produces it is what Section~\ref{sec:geometry}
answers.

\subsection{Joint first-order geometry improves sparse selection}
\label{sec:geometry}

\begin{figure}[t]
    \centering
    \includegraphics[width=\linewidth]{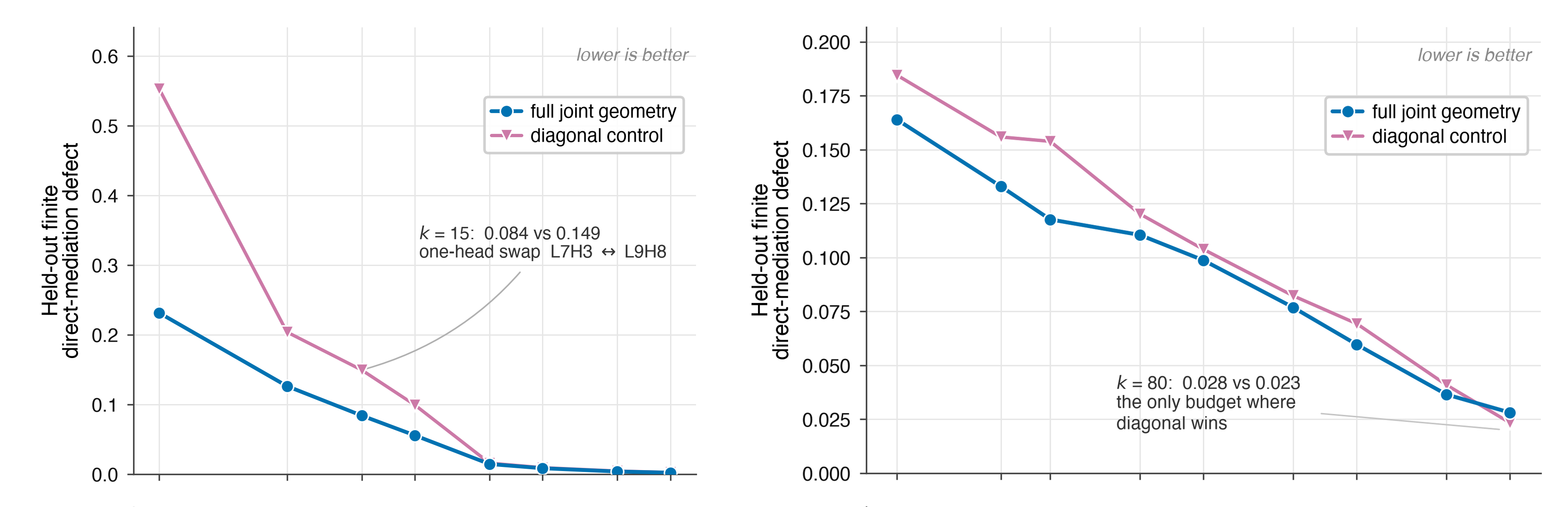}
    \caption{\textbf{Joint-geometry ablation.} Held-out finite direct-mediation defect across all budgets, with the paired difference and confidence interval shown below.}
    \label{fig:geometry-appendix}
\end{figure}

Because Espalier differs from the baselines in both scoring and search,
the matched-budget comparison cannot by itself identify the benefit of joint
geometry. We therefore compare full and diagonal objectives using the same
contribution matrix and the same task-specific search:
\[
L_{\mathrm{full}}(S)
    = \left\|\sum_{b\notin S} c_b\right\|_2^2,
\qquad
L_{\mathrm{diag}}(S)
    = \sum_{b\notin S}\|c_b\|_2^2.
\]
By Equation~\eqref{eq:joint_geometry}, they differ exactly by the
off-diagonal cross-candidate terms. Figure~\ref{fig:geometry-appendix} shows that retaining the off-diagonal geometry materially improves sparse selection. \textbf{Inclusion of cross-candidate terms lowered held-out finite mediation RMS in 8/8 budgets for IOI and 8/9 budgets for Acronyms}. This improvement is the most pronounced in sparser regimes. 
The geometry ablation uses a separate budget grid and an earlier held-out population from Section~\ref{sec:benchmark}, so its values are not interchangeable with Table~\ref{tab:matched-budget-exact}. At $k=15$ the interface is identical in both experiments; $0.08409$ versus $0.078629$ reflects only the different held-out populations.

The $k=15$ comparison is particularly informative:
$M_R(S_{\mathrm{full}},1)=0.08409$  vs  $M_R(S_{\mathrm{diag}},1)=0.14946$, a difference of $M_{\mathrm{diag}}-M_{\mathrm{full}}=0.06537$ with $95\%~\mathrm{CI}=[0.06004,0.07049]$. Yet the two interfaces differ by only one head: the full-geometry selector retains L7H3 where the diagonal selector retains L9H8, suggesting that the gain cannot
be attributed to selecting an entirely different collection of
large-attribution heads. Rather, once the other fourteen heads are fixed,
the head preferred by its individual contribution energy is substantially
worse under finite intervention than the head preferred after accounting
for its contribution relative to the rest of the set. 

The same effect replicates on Acronyms, where full geometry has lower
held-out defect at 8 of 9 budgets by point estimate
(Figure~\ref{fig:geometry-appendix}, right). At the sparse $k=8$ operating point, $M_R(S_{\mathrm{full}},1)=0.132982$, $M_R(S_{\mathrm{diag}},1)=0.155884$, with $M_{\mathrm{full}}-M_{\mathrm{diag}}=-0.022902$, and $95\%~\mathrm{cluster~CI}=[-0.030728,-0.014153]$. The diagonal-control value at this budget, $0.155884$, is numerically identical to the AtP\textsuperscript{*} entry at Acronyms $k=8$ in Table~\ref{tab:matched-budget-exact}. At $k=8$, the diagonal selector and AtP\textsuperscript{*} select the same eight-head interface, hence their identical defect of $0.155884$. The advantage is therefore not specific to IOI or to a single sparsity level. The sole reversal occurs at the much denser $k=80$ budget, where the diagonal selector attains defect $0.023391$ compared with $0.028133$ for full geometry. This high-budget reversal is consistent with the value of joint selection being greatest in the sparse regime: when only a small subset can be retained, which heads are complementary or redundant matters strongly, whereas that combinatorial choice becomes less consequential as most of the 144 candidate heads are included. Paired 95\% intervals favour full geometry at all eight IOI budgets and seven of nine Acronym budgets; the Acronym interval includes zero at $k=20$, while at $k=80$ it favours the diagonal control.

Together, these results isolate a specific advantage of Espalier over
independent attribution ranking. Both objectives use exactly the same
first-order contribution vectors; the diagonal control discards only the
cross-head terms $\langle c_b,c_{b'}\rangle$. Its poorer finite-intervention
performance therefore is direct evidence that a head's usefulness is not a property of the head alone. Under otherwise identical conditions, it depends on which other heads are retained alongside it.

\subsection{Predictive validity}
\label{sec:predictive}

Appendix~\ref{app:formal} shows that $\delta_R(S)=\lim_{\alpha\to0}M_R(S,\alpha)$ (Equation~\eqref{eq:finite_limit}). Whether this first-order surrogate continues to rank interfaces accurately at the full intervention scale $\alpha=1$ is therefore an empirical question.

To test this at fixed complexity, we construct a structured ``swap
cloud'' around frozen matched-budget interfaces at IOI $k=15$ and
Acronyms $k=8$. For each task, four unique selector-produced interfaces
serve as anchors, from which we generate 24 additional unique interfaces
by replacing subsets of heads while preserving cardinality. The complete
interface manifest is frozen before any held-out evaluation. We compute
$\delta_R(S)$ using the calibration contribution matrix and independently
evaluate $M_R(S,1)$ on the disjoint held-out set. Fixing $k$ removes
interface size as an explanation for the relationship, while the swaps
produce distinct structured interfaces spanning a graded range of causal
fidelity. We report Spearman rank correlation, since the relevant
question for circuit selection is whether lower calibration defect
predicts lower held-out finite causal error. We examine the $24$ perturbed
interfaces with the four selector anchors excluded, then restrict to the
single-swap stratum to test a smaller substitution distance.

With the anchors removed, calibration defect ranks held-out finite defect
at $\rho=0.9957$ on IOI and $0.9887$ on Acronyms. Calibration defect spans
$9.8\times$ and $6.8\times$ in these swaps-only populations, and $12.5\times$
and $9.0\times$ when anchors are included
(Table~\ref{tab:predictive-validity-full}).
In the pre-specified $m=1$ stratum, the eight interfaces per task are each
one head substitution from an anchor. On each task, $27$ of $28$ pairs are
concordant and one is discordant ($\rho=0.976$). The calibration-defect
span is still $3.5\times$ on IOI and $4.0\times$ on Acronyms, so the result
leaves fine-grained resolution among nearly tied interfaces open.
The stratification and interpretation rule were fixed and hashed before
computing these correlations. Appendix~\ref{app:predictive-validity} gives
the generation procedure, exact-permutation diagnostics, and plots.

\subsection{Direct mediation and standalone sufficiency are separate estimands}
\label{sec:abc}

Section~\ref{sec:introduction} distinguished two things a sparse abstraction
might preserve and noted that circuit discovery often treats them as proxies
for a single notion of faithfulness. Applied to the same frozen, prospectively
selected interfaces they are not interchangeable, but how far apart they fall is
task- and specification-dependent rather than uniform. This is a result about
evaluation practice, not about the efficacy of Espalier.

\paragraph{The two assays.}
Under direct mediation, all eligible heads begin corrupt and the heads in $S$ are
restored to their clean activations, so low finite defect establishes that $S$
suffices to \emph{transmit} the clean--corrupt effect given the surrounding
corrupt computation. Under standalone mean ablation, selected heads instead
remain live and recompute, while omitted heads are replaced by reference means
\citep{wang2023ioi,miller2024faithfulness}. Patching can therefore bypass the
need to \emph{generate} the portion of the effect mediated through the patched
activation, while a head left to recompute under mean ablation is not guaranteed
to reconstruct its clean output. This is the dependence/production contrast of
\citet{hall2004}.

\paragraph{Design.}
We evaluate the frozen matched-budget interfaces at published-circuit
cardinality ($k=26$ IOI, $k=8$ Acronyms). No method is re-selected and no
standalone result was consulted during selection. The assay is a whole-head
analogue of the published mean ablations
\citep{wang2023ioi,garciacarrasco2024acronyms}, not an exact reimplementation;
Appendix~\ref{app:mean-ablation} enumerates the differences and defines
$E_{\mathrm{stand}}(S)$, the normalised promptwise RMS deviation from intact
scores.

On IOI at $k=26$, Espalier moves from first among five selectors under direct
mediation to fifth under standalone mean ablation, with intact-score
retention $0.172$ and $E_{\mathrm{stand}}=0.810$. AtP ranks first in standalone
error, with retention $0.343$ and error $0.663$
(Table~\ref{tab:standalone-sufficiency}). The external structural reference
Wang-26 yields retention $0.750$ and error $0.315$ in a separate evaluation
with a different prompt population and ablation reference. On Acronyms,
EAP-IG moves from fifth in direct mediation to first in standalone error.

In the separately frozen population of $80$ additional fixed-cardinality
interfaces per task, Spearman agreement is $\rho=+0.26$ on IOI ($41.6\%$ of
pairs invert) and $+0.89$ on Acronyms ($14.1\%$ invert). The generated
interfaces share selector anchors, so the bootstrap intervals in
Appendix~\ref{app:mean-ablation} are descriptive. Changing only the IOI ablation reference
to means derived from the ABB$\leftrightarrow$BAA contrast raises agreement to
$\rho=0.58$, with $28.4\%$ of pairs still inverted \citep{miller2024faithfulness}.
The alternative Acronym reference barely changes the standalone scores,
leaving reference sensitivity on Acronyms unresolved. Task and reference
effects cannot be disentangled by the comparison across tasks.

Limited family coverage is one candidate explanation for the IOI reversal.
Espalier represents $4$ of the $7$ published functional families, while AtP
and AtP* each represent $6$, despite all three recovering $17$ of the $26$
Wang heads (Table~\ref{tab:published-overlap}). Among the $80$ generated IOI
interfaces, the correlation between coverage and standalone error is weak
($\rho=-0.28$; Appendix~\ref{app:mean-ablation}). An intervention isolating
coverage would be needed to test this explanation.

Use direct-mediation defect to select interfaces that preserve transmission
of a specified clean--corrupt effect. When the goal is to reproduce the
behaviour with the omitted components replaced by reference activations,
select and evaluate for standalone sufficiency under that reference.
External downstream validation of either criterion remains open.

\section{Scope and limitations}
\label{sec:discussion}

\paragraph{What is and is not claimed.}
Espalier discovers sparse \emph{causal interfaces}, not intervention-independent
``true circuits''. Within that reading the evidence is bounded in three ways. We evaluate one model,
GPT-2 Small, on two controlled algorithmic tasks. 
Our candidate universe is attention-head outputs, so the results do not
extend to MLPs, neurons, sparse features, individual Q/K/V sites, or
arbitrary computational edges; in particular our AtP* baseline uses
GradDrop at the matched head-output granularity rather than the full
Q/K/V/O AttentionNodes variant \citep{kramar2024atpstar}. And a single
clean--corrupt family and a single root receiver are studied throughout.
The frozen EAP adapter's batch-weighting artefact is documented in
Appendix~\ref{app:gradient-based-methods}. Appendix~\ref{app:stability}
reports one Acronym resampling seed with higher held-out defect, and
Appendix~\ref{app:amortisation-disclosure} records the scope deviation in a
validation-only replay of an existing stability record.

\paragraph{Approximation and search.}
Espalier preserves joint geometry among \emph{first-order} contribution
profiles. As with other gradient-based approximation methods \citep{nanda2023atp,syed2024eap,hanna2024eapig,kramar2024atpstar}, the local derivation is exact only in the small-intervention limit, so its usefulness at full intervention scale is ultimately an empirical fact established by the predictive-validity experiments rather than a theorem. Finally, subset search is heuristic on both tasks, so better optimisation could improve either frontier from the same cached contribution matrix. The construction also extends to selected $Q$/$K$/$V$ ports (Appendix~\ref{app:recursion}), but is not exercised here.

\paragraph{The standalone comparison is reference-relative.}
Changing only the IOI reference from genuine-ABC means to means derived from the ABB$\leftrightarrow$BAA contrast moves median intact-score retention from $0.20$ to $0.94$ and rank agreement with direct mediation by $\Delta\rho=+0.32$ (95\% CI $[0.11,0.51]$; Appendix~\ref{app:mean-ablation}). This post-hoc experiment tests only one alternative construction per task and lacks an activation-space measure of reference distance, so standalone sufficiency values are not comparable across reference constructions.

A fuller comparison, including intervention-based notions of circuit faithfulness, is given in Appendix~\ref{app:related-work}.

\section{Conclusion}
\label{sec:conclusion}
Espalier scores interfaces by the promptwise first-order effect they omit rather than by independently scalarised attributions. On GPT-2 Small IOI and Acronym Prediction, its defect ranks held-out causal error within the tested fixed-cardinality families and yields lower held-out defect than EAP, EAP-IG,
and AtP* in all tested cells, and than AtP in 13/14 with one identical-selection tie. Direct-mediation fidelity does not imply standalone sufficiency: the same frozen interfaces reorder under mean ablation, with disagreement depending on the reference distribution.

\appendix

\section{Formal derivation of the interface defect}
\label{app:formal}

We provide a full derivation of the method outlined in
Section~\ref{sec:method}.

\subsection{Measuring direct-path task sensitivity}

Fix a receiver $R$. At the root, $R$ denotes the final residual-stream
location from which the task score is read out. Let $H_{i,R}$ denote the
activation space at that receiver for prompt $i$. Associated with $R$ is
a scalar task-score function
\[
    G_{i,R}:H_{i,R}\to\mathbb{R},
\]
which maps the receiver activation to the task-specific quantity of
interest \citep{wang2023ioi,garciacarrasco2024acronyms}. For IOI, for example,
\[
    G_{i,R}(h)
    =
    \operatorname{logit}_{IO}(h)
    -
    \operatorname{logit}_{S}(h),
\]
while for Acronyms,
\[
    G_{i,R}(h)
    =
    \operatorname{logit}_{A_i}(h)
    -
    \max_{\ell\in\mathcal{L}_{\mathrm{cap}}\setminus\{A_i\}}
    \operatorname{logit}_{\ell}(h).
\]
Later in the recursion, $R$ may instead be query, key, or value inputs to a selected attention head. Let
\[
    \mathcal{B}_R=\{b_1,\ldots,b_B\}
\]
denote the eligible upstream candidate components for receiver $R$;
in our experiments these are attention heads. For prompt $i$ and
candidate head $b\in\mathcal{B}_R$, let $H_{ib}$ denote the vector
space containing the output contribution of head $b$. We form the
direct-sum source space
\begin{equation}
    H_{i,\mathcal{B}_R}
    :=
    \bigoplus_{b\in\mathcal{B}_R} H_{ib}.
\end{equation}
to be taken after output projection and before summation across heads. For each candidate head $b\in\mathcal{B}_R$, let $\iota_b : H_{ib} \hookrightarrow H_{i,\mathcal{B}_R}$ denote the canonical inclusion of the $b$th head-output space into the joint source space, explicitly, $\iota_b(\Delta h_{ib})=(0,\ldots,0,\Delta h_{ib},0,\ldots,0).$ Define the \textit{frozen direct-path computation}
\begin{equation}
    F^{\mathrm{dir}}_{i,R}
    :
    H_{i,\mathcal{B}_R}
    \to
    H_{i,R}.
\end{equation} such that:
\begin{itemize}
    \item candidate head outputs are source variables;
    \item attention-head outputs lying between the candidate source and receiver, but not designated as source candidates, are frozen to their corrupt values;
    \item residual additions, MLPs, required layer norms, and other operations on the path are recomputed;
    \item no unintended attention head is allowed to mediate the declared direct path.
\end{itemize}
This map is constructed to carry changes in the candidate heads to the receiver
$R$ by preventing later attention heads from introducing any mediated effects from intermediary attention heads, while allowing all other backbone operations to proceed regularly. Composing this map with $G_{i,R}$ gives the scalar-valued effect of a candidate head on the task score function, and pre-composing with the inclusion map $\iota_b$ isolates the effect on $R$ for a specific candidate attention head $b$: 
\[
H_{ib}
\overset{\iota_b}{\hookrightarrow}
H_{i,\mathcal{B}_R}
\xrightarrow{\,F^{\mathrm{dir}}_{i,R}\,}
H_{i,R}
\xrightarrow{\,G_{i,R}\,}
\mathbb{R}.
\]
To measure which changes at the receiver matter for the task, we
differentiate the scalar task-score function with respect to the receiver
activation. At the corrupted basepoint, define the covector
\[
    r_{i,R}
    :=
    D G_{i,R}\!\left(h^{\mathrm{corrupt}}_{i,R}\right)
    \in H_{i,R}^{*}.
\]
such that $r_{i,R}$ measures the local sensitivity of the task score to changes in
the receiver activation. For a small perturbation
$\Delta h_{i,R}\in H_{i,R}$,
\begin{equation}
  G_{i,R}(h^{\mathrm{corrupt}}_{i,R}+\Delta h_{i,R})
    -
    G_{i,R}(h^{\mathrm{corrupt}}_{i,R})
    =
    \left\langle r_{i,R},\Delta h_{i,R}\right\rangle
    +
    o(\|\Delta h_{i,R}\|).
\label{ref:difference}
\end{equation}
Pulling back this covector along the frozen direct-path map gives: 
\[
    r_{ib}
    :=
    D\!\left(
        F^{\mathrm{dir}}_{i,R}\circ\iota_b
    \right)^{\!\top}
    r_{i,R}
    \in H_{ib}^{*}.
\]
By the reverse-mode chain rule. Equivalently, $r_{ib}
    =
    D_bF^{\mathrm{dir}\,\top}_{i,R}\,r_{i,R}.
$ Morally, this quantity measures which infinitesimal changes to head $b$ would matter for the downstream task score through the declared
direct path.

\subsection{Promptwise contributions}

For prompt $i$ and candidate head $b\in\mathcal{B}_R$, define the
clean-minus-corrupt perturbation
\[
v_{ib}
:=
h^{\mathrm{clean}}_{ib}
-
h^{\mathrm{corrupt}}_{ib},
\]
and collect these into the simultaneous full-candidate perturbation
$v_i=(v_{ib})_{b\in\mathcal{B}_R}\in H_{i,\mathcal{B}_R}$. Since both $v_i$ and $r_{i,\mathcal{B}_R}$ decompose over the direct-sum
source space, their pairing is additive across candidate heads:
\begin{equation}
    \left\langle r_{i,\mathcal{B}_R}, v_i \right\rangle
    =
    \sum_{b\in\mathcal{B}_R}
    \left\langle r_{ib}, v_{ib} \right\rangle.
\end{equation}
This gives a natural promptwise contribution for each candidate:
\[
    c_{ib}
    :=
    \left\langle r_{ib}, v_{ib} \right\rangle,
    \qquad
    d_{i,R}
    :=
    \left\langle r_{i,\mathcal{B}_R}, v_i \right\rangle
    =
    \sum_{b\in\mathcal{B}_R} c_{ib}.
\]
Where $c_{ib}$ is the first-order task-score contribution of head $b$ on
prompt $i$ through the given direct path, while $d_{i,R}$ is the
corresponding effect of the complete candidate interface. The contribution
$c_{ib}$ is prompt-specific and signed: a head may reinforce the full
first-order task effect on one prompt while opposing it on another.

Collecting these contributions over $N$ calibration prompts gives the
\textit{contribution matrix} $C_R$:
\begin{equation}
    C_R=[c_{ib}]\in\mathbb{R}^{N\times B}.
\end{equation}
Writing the $b$th column as $c_b\in\mathbb{R}^N$, the vector of full
promptwise effects is
\[
    d_R
    =
    C_R\mathbf{1}
    =
    \sum_{b\in\mathcal{B}_R} c_b.
\]
\subsection{Interface defect}

We now use the prompt-wise contributions to score a candidate interface. Let
$S\subseteq\mathcal{B}_R$ be the set of retained heads, and let
$z\in\{0,1\}^B$ be its indicator vector, so that $z_b=1$ exactly when
$b\in S$. On the direct-sum perturbation space, define the corresponding
blockwise gate
$
    P_z\bigl((\Delta h_{ib})_{b\in\mathcal{B}_R}\bigr)
    :=
    (z_b\Delta h_{ib})_{b\in\mathcal{B}_R}.
$
which preserves perturbations to retained heads and removes those to
omitted heads. The first-order task-score effect transmitted through this
interface on prompt $i$ is therefore
\begin{equation}
    \left\langle r_{i,\mathcal{B}_R},P_zv_i\right\rangle
    =
    \sum_{b\in\mathcal{B}_R}z_b
    \left\langle r_{ib},v_{ib}\right\rangle
    =
    \sum_{b\in\mathcal{B}_R}z_bc_{ib}
    =
    (C_Rz)_i .
\end{equation}
Since the complete candidate interface has first-order effect
$d_{i,R}=(C_R\mathbf{1})_i$, the effect omitted by the retained interface is
$    e_{i,R}(z)
    :=
    d_{i,R}-(C_Rz)_i .
$ Collecting these residual effects over prompts gives
\begin{equation}
    e_R(z)
    =
    d_R-C_Rz,
    \qquad
    e_R(S)
    =
    d_R-\sum_{b\in S}c_b .
\end{equation}

We define the \emph{interface defect} as the RMS size of this omitted
first-order effect relative to that of the complete candidate interface:
\begin{equation}
    \delta_R(S)
    :=
    \sqrt{
        \frac{
            \left\|
                d_R-\sum_{b\in S}c_b
            \right\|_2^2
        }{
            \|d_R\|_2^2+\epsilon
        }
    }
    =
    \sqrt{
        \frac{\|d_R-C_Rz\|_2^2}
        {\|d_R\|_2^2+\epsilon}
    } .
    \label{eq:appendix-interface-defect}
\end{equation}
Hence $\delta_R(S)$ measures how much of the task-conditioned first-order
effect of the complete candidate interface is lost when only the heads in
$S$ are retained. The denominator is constant across subsets for a fixed
receiver, so subset selection is determined entirely by the residual
$\|d_R-C_Rz\|_2^2$; the normalisation gives the defect a receiver-relative
scale. Appendix~\ref{app:search} expands this residual to show where the joint
cross-candidate geometry enters.

\subsection{Relationship to finite direct mediation}

To relate the interface defect to the finite intervention used for causal
evaluation, let $h^{\mathrm{corrupt}}_{i,\mathcal B_R}$ denote the tuple
of corrupted candidate-head activations, and let $P_S$ denote the
blockwise gate that retains exactly the heads in $S$. For intervention
scale $\alpha$, define the full and retained finite task-score effects by
\begin{align}
\Delta^{\mathrm{full}}_{i,R}(\alpha)
&:=
G_{i,R}\!\left(
F^{\mathrm{dir}}_{i,R}
\left(h^{\mathrm{corrupt}}_{i,\mathcal B_R}+\alpha v_i\right)
\right)
-
G_{i,R}\!\left(
F^{\mathrm{dir}}_{i,R}
\left(h^{\mathrm{corrupt}}_{i,\mathcal B_R}\right)
\right),\\
\Delta^{S}_{i,R}(\alpha)
&:=
G_{i,R}\!\left(
F^{\mathrm{dir}}_{i,R}
\left(h^{\mathrm{corrupt}}_{i,\mathcal B_R}
+\alpha P_Sv_i\right)
\right)
-
G_{i,R}\!\left(
F^{\mathrm{dir}}_{i,R}
\left(h^{\mathrm{corrupt}}_{i,\mathcal B_R}\right)
\right).
\end{align}
Thus $\Delta^{\mathrm{full}}_{i,R}(\alpha)$ moves every candidate head
from its corrupted activation toward its clean activation, whereas
$\Delta^{S}_{i,R}(\alpha)$ moves only the heads retained in $S$, with
both effects evaluated under the same frozen direct-path computation.

We define the finite direct-mediation defect at intervention scale
$\alpha$ as
\begin{equation}
M_R(S,\alpha)
:=
\sqrt{
\frac{
\sum_i
\left(
\Delta^{\mathrm{full}}_{i,R}(\alpha)
-
\Delta^{S}_{i,R}(\alpha)
\right)^2
}{
\sum_i
\left(
\Delta^{\mathrm{full}}_{i,R}(\alpha)
\right)^2
+\alpha^2\epsilon
}
}.
\label{eq:finite-direct-mediation}
\end{equation}
At $\alpha=1$, this is exactly the finite-scale defect used in our
evaluation.

We now show that the interface defect is the first-order limit of this
finite intervention. Assume that the compositions above are twice
continuously differentiable in a neighbourhood of the corrupted
basepoint. By the chain rule and the definitions in the preceding
sections,
\begin{equation}
\left.
\frac{d}{d\alpha}
\Delta^{\mathrm{full}}_{i,R}(\alpha)
\right|_{\alpha=0}
=
d_{i,R},
\qquad
\left.
\frac{d}{d\alpha}
\Delta^{S}_{i,R}(\alpha)
\right|_{\alpha=0}
=
(C_R\mathbf{1}_S)_i.
\end{equation}
Since both finite effects vanish at $\alpha=0$, Taylor expansion gives
\begin{align}
\Delta^{\mathrm{full}}_{i,R}(\alpha)
&=
\alpha d_{i,R}+O(\alpha^2),\\
\Delta^{S}_{i,R}(\alpha)
&=
\alpha(C_R\mathbf{1}_S)_i+O(\alpha^2).
\end{align}
Recalling
$e_{i,R}(S)=d_{i,R}-(C_R\mathbf{1}_S)_i$, we therefore have
\begin{equation}
\Delta^{\mathrm{full}}_{i,R}(\alpha)
-
\Delta^{S}_{i,R}(\alpha)
=
\alpha e_{i,R}(S)+O(\alpha^2).
\end{equation}

Because the number of prompts is finite, these promptwise expansions
may be collected in vector form. Squaring and summing gives
\begin{align}
\sum_i
\left(
\Delta^{\mathrm{full}}_{i,R}(\alpha)
-
\Delta^{S}_{i,R}(\alpha)
\right)^2
&=
\alpha^2\|e_R(S)\|_2^2+O(\alpha^3),\\
\sum_i
\left(
\Delta^{\mathrm{full}}_{i,R}(\alpha)
\right)^2
+\alpha^2\epsilon
&=
\alpha^2\left(\|d_R\|_2^2+\epsilon\right)
+O(\alpha^3).
\end{align}
Substituting into Equation~\eqref{eq:finite-direct-mediation} and
cancelling $\alpha^2$ therefore yields
\begin{equation}
\lim_{\alpha\to0}M_R(S,\alpha)
=
\sqrt{
\frac{
\|e_R(S)\|_2^2
}{
\|d_R\|_2^2+\epsilon
}
}
=
\delta_R(S).
\label{eq:finite_limit}
\end{equation}

Thus the interface defect is the intervention-scale-free, first-order
limit of the finite direct-mediation defect under the same frozen
direct-path semantics.

\subsection{Assumptions and numerical stabilisation}

The finite-limit argument above is local. We assume that, for each prompt
$i$ and retained interface $S$, the map
\[
\alpha
\longmapsto
G_{i,R}\!\left(
F^{\mathrm{dir}}_{i,R}
\left(
h^{\mathrm{corrupt}}_{i,\mathcal B_R}
+\alpha P_S v_i
\right)
\right)
\]
is twice continuously differentiable in a neighbourhood of $\alpha=0$.
All derivatives are evaluated at the corrupted basepoint, and the
frozen direct-path semantics are held fixed as $\alpha$ varies. We also
assume $\|d_R\|_2^2+\epsilon>0$, so that the normalised defect is
well-defined.

For Acronyms, the score contains a maximum over competing capital-letter
logits. The preceding derivatives therefore require a unique maximising
competitor at the corrupted basepoint; equivalently, the argument applies
within any neighbourhood in which the identity of the maximising
competitor is unchanged.

The positive stabiliser $\epsilon$ is included for numerical robustness. At fixed intervention scale it is constant across subsets and therefore does not affect ranking; however, the $\alpha^2$ scaling in the finite family is required for the normalised small-intervention limit to equal $\delta_R$ exactly. In our experiments we use $\epsilon=10^{-6}$. It is constant across subsets
for a fixed receiver and therefore does not affect their ranking. In the
finite direct-mediation family of Section~\ref{sec:estimand}, the stabiliser is
scaled as $\alpha^2\epsilon$, so that the normalisation is consistent
across intervention scales and
$\lim_{\alpha\to0}M_R(S,\alpha)=\delta_R(S)$ holds exactly under the
assumptions above.

\subsection{Beyond attention-head interfaces}

The interface-defect construction is not specific to attention heads. More
generally, let $q:H\to H$ be any differentiable intermediate
representation or reconstruction map. Around a basepoint $h$, its local
action is given by the Jacobian $Dq(h)$, so the same first-order
request-preservation argument applies to the task-relevant information
transmitted through that interface.

Sparse autoencoders \citep{cunningham2023sae} provide one natural extension. For an encode--decode
map $q=D\circ E$, the local interface is $Dq(h)$; moreover, because the
decoder reconstructs activations as a sum of feature contributions,
individual SAE features could be treated as additive candidate blocks,
yielding a prompt-by-feature contribution matrix analogous to $C_R$.
This suggests a feature-level version of Espalier that performs joint
selection over SAE features rather than ranking features independently \citep{marks2025featurecircuits}.
We leave such interfaces to future work; the experiments in this paper
validate only attention-head interfaces.

\section{Joint geometry and search}
\label{app:search}

\subsection{Joint and diagonal objectives}

For a receiver $R$, define the unnormalised interface loss
\[
    L_R(S)
    :=
    \left\|
        d_R-\sum_{b\in S}c_b
    \right\|_2^2.
\]
Since $d_R=\sum_{b\in\mathcal B_R}c_b$, this can equivalently be written
in terms of the omitted heads,
\begin{equation}
    L_R(S)
    =
    \left\|
        \sum_{b\notin S}c_b
    \right\|_2^2
    =
    \sum_{b\notin S}\|c_b\|_2^2
    +
    2
    \sum_{\substack{b<b'\\b,b'\notin S}}
    \langle c_b,c_{b'}\rangle .
    \label{eq:joint-loss}
\end{equation}
The first term contains the individual contribution energies, while the
second retains the cross-candidate geometry of the promptwise
contribution profiles. These cross terms are still entirely first-order:
they arise from jointly evaluating first-order contribution vectors and
do not represent higher-order nonlinear interactions in the transformer.

Writing $z\in\{0,1\}^B$ for the retained-head indicator and defining
\[
    G_R:=C_R^\top C_R,
    \qquad
    g_R:=C_R^\top d_R,
\]
gives the equivalent quadratic form
\begin{equation}
    L_R(z)
    =
    z^\top G_R z
    -
    2g_R^\top z
    +
    d_R^\top d_R .
    \label{eq:gram-objective}
\end{equation}
The diagonal entries $(G_R)_{bb}=\|c_b\|_2^2$ measure individual
contribution energy, whereas the off-diagonal entries
$(G_R)_{bb'}=\langle c_b,c_{b'}\rangle$ measure promptwise alignment or
cancellation between candidates.

To isolate the effect of this joint geometry, we define a diagonal
control using the same cached contribution matrix but remove all
cross-candidate terms:
\begin{equation}
    L_R^{\mathrm{diag}}(S)
    :=
    \sum_{b\notin S}\|c_b\|_2^2 .
    \label{eq:diagonal-objective}
\end{equation}
Thus the full and diagonal selectors differ only in whether the
off-diagonal terms of $C_R^\top C_R$ are retained. All calibration
prompts, candidate heads, contribution vectors, budgets, and held-out
evaluators are otherwise identical.

\subsection{Offline subset search}

\paragraph{IOI: feasible backward elimination.}
For the thresholded objective, we begin from the complete candidate set
$S_0=B_R$, for which the residual is zero, and greedily delete feasible
candidates. This is the search used for the frozen IOI frontier. At a current set
$S$, let
\[
    e_S
    :=
    d_R-\sum_{b\in S}c_b.
\]
Deleting head $b\in S$ changes the residual to
$e_{S\setminus\{b\}}=e_S+c_b$, and hence
\begin{equation}
    \|e_S+c_b\|_2^2
    =
    \|e_S\|_2^2+\|c_b\|_2^2+2\langle e_S,c_b\rangle .
    \label{eq:deletion-marginal}
\end{equation}
At each step we consider all one-head deletions that remain feasible,
\[
    \mathcal D(S)
    :=
    \left\{
        b\in S:
        \delta_R(S\setminus\{b\})\leq\tau
    \right\},
\]
and, if $\mathcal D(S)$ is nonempty, delete
\begin{equation}
    b^\star
    \in
    \arg\min_{b\in\mathcal D(S)}
    \delta_R(S\setminus\{b\}).
    \label{eq:backward-delete}
\end{equation}
Exact ties are broken deterministically by candidate identity. The search
terminates when no further feasible one-head deletion exists. The
terminal interface $S^\star$ therefore satisfies
\[
    \delta_R(S^\star)\leq\tau,
    \qquad
    \delta_R(S^\star\setminus\{b\})>\tau
    \quad
    \text{for all }b\in S^\star,
\]
so it is \emph{1-deletion-minimal}. This does not imply global
minimum cardinality: because the objective is non-modular, a coordinated
multi-head replacement can in principle improve on a set for which every
single deletion is infeasible.

For clarity, the receiver-level search is:

\begin{algorithm}[t]
\caption{Feasible backward elimination used for the IOI frontier.}
\label{alg:backward-elimination}
\begin{algorithmic}[1]
\State $d \gets C_R\mathbf{1}$
\State $D \gets \|d\|_2^2+\epsilon$
\State $S \gets \mathcal{B}_R$
\State $e \gets 0$
\While{true}
    \State $\mathrm{best} \gets \varnothing$
    \State $\delta_{\mathrm{best}} \gets \infty$
    \For{$b\in S$ in frozen candidate order}
        \State $e_b \gets e+c_b$
        \State $\delta_b \gets \sqrt{\|e_b\|_2^2/D}$
        \If{$\delta_b \leq \tau$ and $\delta_b < \delta_{\mathrm{best}}$}
            \State $\mathrm{best} \gets b$
            \State $\delta_{\mathrm{best}} \gets \delta_b$
        \EndIf
    \EndFor
    \If{$\mathrm{best}=\varnothing$}
        \State \textbf{break}
    \EndIf
    \State $e \gets e+c_{\mathrm{best}}$
    \State $S \gets S\setminus\{\mathrm{best}\}$
\EndWhile
\State \Return $S$
\end{algorithmic}
\end{algorithm}

For IOI, reported budgets are checkpoints on this nested deletion path.
For Acronyms, each $k$ is instead solved independently by fixed-$k$ beam
search followed by one-swap variable-neighbourhood descent, so no nesting is
assumed. Within each task, the diagonal control uses the same search as the
full objective and differs only in the subset objective. Computation is
performed from the frozen contribution matrix in float64; after $C_R$ is
constructed, no additional model forward passes or VJPs are required for
subset scoring.

\paragraph{Acronyms: fixed-cardinality search.}
The frozen Acronym frontier optimises the full joint objective separately at
each requested cardinality using fixed-$k$ beam search followed by one-swap
variable-neighbourhood descent. Unlike backward elimination, these solutions
are not constrained to form a nested sequence.

For backward elimination, the deletion scores can be evaluated incrementally
using Equation~\eqref{eq:deletion-marginal}. With $B$ initial candidates, at
most $B$ deletions are accepted and at most
$B(B+1)/2=O(B^2)$ candidate subsets are scored. This cost is ordinary
cached matrix arithmetic rather than $O(B^2)$ model interventions.

\subsection{Diagnostic geometry control}

The diagonal ablation provides a particularly direct test of whether the
off-diagonal terms in Equation~\eqref{eq:joint-loss} affect which heads
are selected. Both selectors receive exactly the same $C_R$; the
diagonal selector simply removes the terms
$\langle c_b,c_{b'}\rangle$ before search. Consequently, differences
between their selected interfaces cannot be attributed to different
gradients, perturbations, calibration prompts, or candidate universes.

The geometry-ablation frontier uses the budget grid of Section~\ref{sec:geometry}, not the matched-budget grid of Section~\ref{sec:benchmark}; within each task both arms of this control use that task's own search, so no comparison here contrasts backward elimination with fixed-$k$ beam search. The $k=15$ interface is identical in both experiments; $0.08409$ versus $0.078629$ reflects different held-out prompt sets.

The IOI $k=15$ comparison gives a useful local diagnostic. The full and
diagonal selectors agree on 14 of 15 heads, differing only in that the
full-geometry interface contains L7H3 whereas the diagonal interface
contains L9H8. Despite this one-head difference, their held-out finite
direct-mediation defects are
\[
    M_R(S_{\mathrm{full}},1)=0.08409,
    \qquad
    M_R(S_{\mathrm{diag}},1)=0.14946,
\]
a paired difference of $0.06537$ with 95\% CI
$[0.06004,\,0.07049]$. Thus the improvement does not require replacing
the interface wholesale: once the other fourteen heads are fixed, the
candidate preferred by its individual contribution energy is markedly
worse under finite intervention than the candidate preferred when its
relationship to the rest of the retained set is taken into account.

Across the full geometry-ablation frontier, the full objective yields
lower held-out finite direct-mediation defect at all eight evaluated IOI
budgets and at eight of nine Acronym budgets. The sole Acronym reversal
occurs at the dense $k=80$ budget. Because all other elements of the
selection and evaluation pipeline are held fixed, this control isolates
the contribution of the cross-candidate geometry retained by Espalier.

\section{Predictive validity of the interface defect}
\label{app:predictive-validity}

\subsection{Fixed-cardinality swap-cloud construction}

The small-intervention result in Appendix~\ref{app:formal} does not by
itself guarantee that the interface defect remains predictive at the
full intervention scale $\alpha=1$. We therefore construct a population
of distinct, fixed-cardinality interfaces whose memberships vary while
all other aspects of the evaluation are held fixed.

We run this experiment at IOI $k=15$ and Acronyms $k=8$. For each task,
we begin from the frozen matched-budget selections produced by Espalier,
EAP, EAP-IG, AtP, and AtP*. Identical memberships are collapsed before
generating perturbations: AtP and AtP* coincide for IOI $k=15$, while
Espalier and AtP coincide for Acronyms $k=8$. This leaves four unique
anchor interfaces per task.

For an anchor $S_0$ and swap distance $m$, we construct a perturbed
interface by sampling $m$ heads from $S_0$ and replacing them with $m$
heads sampled from $\mathcal B_R\setminus S_0$. Cardinality is therefore
held exactly fixed. We use
\[
    m\in\{1,4,8\}\quad\text{for IOI},
    \qquad
    m\in\{1,2,4\}\quad\text{for Acronyms},
\]
with two independently generated interfaces for each
(anchor, swap-distance) pair. Together with the four unperturbed anchors,
this yields 28 unique interfaces per task, of which 24 are swap-generated.
All memberships are deduplicated and validated against the frozen
candidate universe.

The complete 56-interface manifest was generated deterministically with
seed \texttt{20260825} and frozen before any held-out causal outcomes were
accessed. No held-out result was used to generate, filter, or select an
interface.

\subsection{Calibration and held-out evaluation}

For each frozen interface $S$, we compute the calibration interface defect
$\delta_R(S)$ directly from the existing contribution matrix $C_R$; this
requires no additional model forwards or VJPs. We then evaluate the same
interface on the disjoint held-out set using the finite direct-mediation
defect $M_R(S,1)$ from Equation~\ref{eq:finite_mediation}. The held-out
assay is unchanged from the matched-budget benchmark: selected heads are
restored from their corrupt activations to their clean activations,
omitted eligible heads remain corrupt, and the remaining direct-path
backbone is recomputed normally.

Our primary statistic is Spearman rank correlation between calibration
$\delta_R(S)$ and held-out $M_R(S,1)$. We report two populations. The
\emph{all} population contains the four anchors and 24 perturbed
interfaces, while the stricter \emph{swaps-only} population removes the
anchors entirely. The latter tests whether predictive validity persists
among alternative perturbed interfaces rather than being driven simply
by separating the original selector outputs from degraded controls.
Pearson correlation is reported as a secondary diagnostic.

\subsection{Results and diagnostics}

Table~\ref{tab:predictive-validity-full} shows that calibration defect
strongly predicts held-out finite causal error on both tasks. Most
importantly, removing every unperturbed selector anchor has little effect:
the swaps-only correlations remain $\rho=0.9957$ for IOI and
$\rho=0.9887$ for Acronyms. Predictive validity therefore persists across
alternative same-cardinality interfaces generated around the structured
anchors, rather than depending on the anchor interfaces themselves.

The experiment also spans a broad range of interface quality. For IOI,
calibration defects range from $0.0856$ to $1.0666$, while held-out
finite defects range from $0.0786$ to $1.0684$. For Acronyms, the
corresponding ranges are $0.1275$--$1.1424$ and $0.1330$--$1.1699$.
The pre-specified diagnostic for near-discrete clustering by swap distance
does not trigger for either task, indicating that the observed
relationship is not merely a separation into distinct bands determined
by the number of swapped heads.

\begin{table}[t]
\centering
\small
\setlength{\tabcolsep}{4pt}
\caption{\textbf{Swap-cloud predictive validity, by interface population.}
Correlation between calibration interface defect $\delta_R(S)$ and held-out
finite direct-mediation defect $M_R(S,1)$ at $\alpha=1$. ``Swaps only'' excludes
the four unperturbed selector anchors; ``$m\le1$'' and ``$m=1$'' restrict to
interfaces within one head substitution of an anchor, the population closest to
the selected frontier. Span is the ratio of largest to smallest calibration
defect in the population, and indicates how much of each correlation is
attributable to range. C/D counts concordant against discordant pairs out of
$n(n-1)/2$ orderable pairs; at small $n$ this, rather than $\rho$, carries the
evidential content. The restricted strata attain identical statistics on the two
tasks because each has $\sum d^2 = 2$, i.e.\ reproduces the held-out ordering up
to one transposition of adjacent ranks --- the smallest non-zero deviation
available at these sample sizes. \dag\ marks the pre-specified primary stratum.}
\label{tab:predictive-validity-full}
\begin{tabular}{llcccccc}
\toprule
Task & Population & $n$ & $\delta_R$ range & Span & Spearman $\rho$ & Kendall $\tau_b$ & C/D \\
\midrule
IOI
    & All                    & 28 & $[0.086,\,1.067]$ & $12.5\times$ & 0.9973 & 0.9788 & 374/4 \\
    & Swaps only             & 24 & $[0.109,\,1.067]$ & $9.8\times$  & 0.9957 & 0.9710 & 272/4 \\
    & Anchors $+\,m\le1$     & 12 & $[0.086,\,0.380]$ & $4.4\times$  & 0.9930 & 0.9697 & 65/1  \\
    & $m=1$\dag              & 8  & $[0.109,\,0.380]$ & $3.5\times$  & 0.9762 & 0.9286 & 27/1  \\
\midrule
Acronyms
    & All                    & 28 & $[0.128,\,1.142]$ & $9.0\times$  & 0.9912 & 0.9524 & 369/9 \\
    & Swaps only             & 24 & $[0.168,\,1.142]$ & $6.8\times$  & 0.9887 & 0.9493 & 269/7 \\
    & Anchors $+\,m\le1$     & 12 & $[0.128,\,0.679]$ & $5.3\times$  & 0.9930 & 0.9697 & 65/1  \\
    & $m=1$\dag              & 8  & $[0.168,\,0.679]$ & $4.0\times$  & 0.9762 & 0.9286 & 27/1  \\
\bottomrule
\end{tabular}
\end{table}

\begin{figure}[t]
    \centering
    \includegraphics[width=\linewidth]{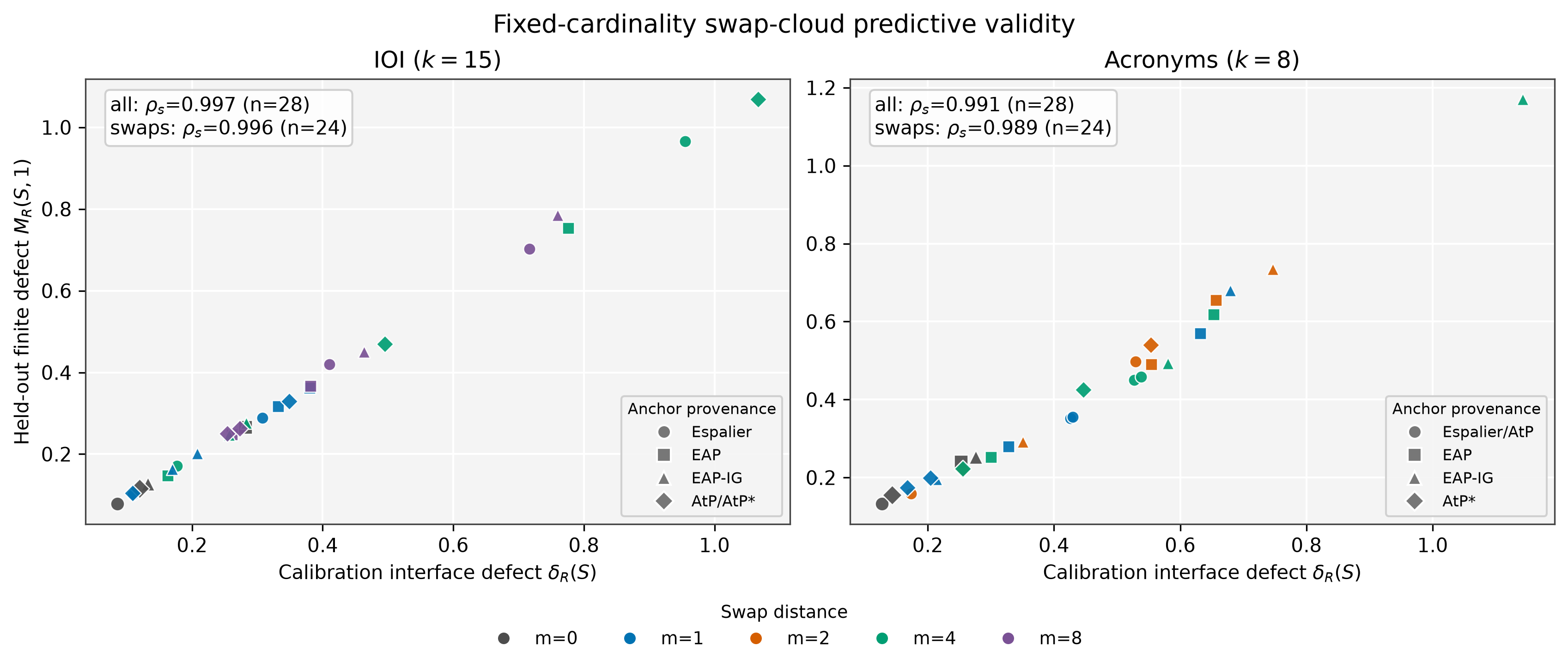}
    \caption{\textbf{Fixed-cardinality predictive-validity swap clouds.}
    Calibration interface defect versus held-out finite direct-mediation
    defect at $\alpha=1$ for IOI $k=15$ and Acronyms $k=8$. Each point
    is a unique interface generated before held-out evaluation; swap
    distance indicates the number of anchor heads replaced while
    cardinality remains fixed.}
    \label{fig:predictive-validity-swap-cloud}
\end{figure}

These results do not establish predictive validity over arbitrary subsets
of the full $2^{|\mathcal B_R|}$ interface space, nor numerical equality
between $\delta_R(S)$ and $M_R(S,1)$. They instead show that, across the
tested fixed-cardinality families of structured and systematically
perturbed interfaces, the first-order defect provides an accurate ranking
of full-scale held-out causal fidelity.

\section{Experimental protocol}
\label{app:experiment-protocol}

\paragraph{Shared setup.}
All experiments use frozen GPT-2 Small \citep{radford2019gpt2} under
TransformerLens, in evaluation mode. The root candidate universe $\mathcal{B}_R$ is the $144$ physical attention-head outputs.
Candidate $(\ell,h)$ is the full-sequence tensor
\texttt{blocks.$\ell$.attn.hook\_result[:,:,$h$,:]}: head $h$'s contribution
\emph{after} its own output projection $W_O$ and \emph{before} summation over
heads and addition to the residual stream, at residual width $768$ and at every
token position. Candidates carry zero-based identifiers
\texttt{L0H0}--\texttt{L11H11}; all selectors are canonicalised to this
representation before evaluation (node adapters:
Appendix~\ref{app:gradient-based-methods}). Each task uses $600$ calibration
and $600$ disjoint held-out clean--corrupt prediction rows. Contribution
matrices and all interface selection use calibration data only, and every
membership is frozen before any held-out evaluation.

\paragraph{Task construction and scores.}
IOI pairs \citep{wang2023ioi} are drawn from four templates with the role
pattern ``$A$ and $B$ \dots\ $B$ \dots\ to'', over $21$ names, five locations
and five objects; names are restricted to those whose leading-space form is a
single GPT-2 token, and BOS is prepended. The corrupt prompt simultaneously
swaps every whole-word occurrence of the two names, sending the clean ABB role
pattern to BAA. Because each name is one token, the two sequences stay
position-aligned, with exactly three tokens changed and no padding or
truncation. The score is
$\mathrm{logit}_{IO}-\mathrm{logit}_{S}$ at the final prompt position, taken at
the \emph{clean} indirect-object and subject vocabulary identifiers.
Calibration is $150$ clean-correct pairs per template; the held-out population
is generated separately and is content-disjoint. Acronym
Prediction \citep{garciacarrasco2024acronyms} uses a pinned three-word source list.
Each of $200$ disjoint bases per split expands into three prediction rows, at
prefix lengths $9$, $10$ and $11$ including BOS, predicting the first, second
and third capital; each source word occupies two tokens and each capital one.
Corruption is assigned per prediction row, in token space, from a within-split
deranged donor base, and replaces either the current source word, all preceding
source words, or the already displayed acronym capitals; the frozen per-split
counts are $334$, $133$ and $133$. The label remains the clean base's capital,
scored as its logit minus the largest logit among the other $25$ single-token
capitals (vocabulary identifiers $32$--$57$). Appendix~\ref{app:mean-ablation} describes the
separate all-corruption distribution used only for standalone mean ablation.
\paragraph{Intervention semantics.}
$M_R(S,\alpha)$ is implemented as follows. Clean and corrupt head-output
tensors are cached once per equal-length batch, and the intervention forward
pass runs on the \emph{corrupt} tokens. At every layer a hook discards the
newly computed per-head output and substitutes a prepared tensor: heads in $S$
receive their cached clean values, and eligible heads omitted from $S$ their
cached corrupt values. All selected heads are restored in the same forward
pass; no single-head effects are summed. Because the receiver is the model
output, every attention-head output on the direct path is overridden this way,
so unintended mediation through later heads is frozen rather than left live.
Head summation, residual additions, layer norms, MLPs, the final normalisation
and the unembedding then recompute normally from the substituted values.
Primary evaluation is at $\alpha=1$, literal full restoration rather than a
scaled perturbation. Every selector is scored by this same evaluator, with
membership as the only method-specific input.

\paragraph{Reproducibility identifiers.}
IOI calibration is generated under seed $260817$ and split under seed $260825$;
the matched-budget held-out population is generated and shuffled under seed
$26081804$. The five Acronym seeds (base selection $1084744472$; calibration
and held-out family assignment $2920948912$ and $3075511666$; calibration and
held-out donor matching $108881071$ and $4139270234$) are the first eight bytes
of SHA-256 of a fixed namespace string with a stage label, reduced modulo
$2^{32}$. The model and tokeniser identifier is \texttt{gpt2}; encoding uses
\texttt{add\_special\_tokens=False} with an explicitly prepended BOS, no
padding and no truncation, and batches are grouped by sequence length. Since
byte-identical regeneration from seeds alone is not guaranteed across
independently resolved tokeniser assets, the authoritative populations are the
distributed token-bearing manifests: the IOI calibration manifest, the
matched-budget IOI held-out prompt file, and the two Acronym prediction-pair
tables with their base and source-provenance records.
Artefact hashes, the frozen environment, freeze chronology, disjointness checks
and independent reconstruction of the reported results are given in
Appendix~\ref{app:reconstruction}.

\section{Existing gradient-based methods, scalarisation, and fairness controls}
\label{app:gradient-based-methods}

\paragraph{Shared protocol.}
All five selectors act on the same $144$ physical GPT-2 Small attention-head
output nodes. Within a task they consume the same $600$ frozen calibration
clean/corrupt pairs, emit interfaces at the same cardinalities, and are scored
on the same disjoint $600$-pair held-out set by one finite direct-mediation
evaluator with no method-specific branch (Section~\ref{sec:benchmark}). Every
selection hash was written before its held-out call, and every held-out record
joins an exact frozen membership.

Write $y_i$ for the positive task score of pair $i$ --- indirect-object minus
subject logit for IOI, correct-capital minus largest other-capital logit for
Acronyms --- and $\ell_i=-y_i$ for the quantity the gradient baselines
differentiate; this global sign is neutralised by their absolute
scalarisations. Let $h^{n}_{ib}$, $h^{c}_{ib}$ be head $b$'s clean and corrupt
outputs, $\Delta h_{ib}=h^{c}_{ib}-h^{n}_{ib}$, and let inner products
contract token position and residual width.

\paragraph{The four attribution baselines.}
EAP \citep{syed2024eap} scores each candidate by
\begin{equation}
s^{\mathrm{EAP}}_b=\Bigl|\tfrac{1}{N}\textstyle\sum_{\beta}\tfrac{1}{B_\beta}
\sum_{i\in\beta}\bigl\langle \Delta h_{ib},\,
\nabla_{h_b}\ell_i\bigr|_{n}\bigr\rangle\Bigr|,
\end{equation}
the absolute value falling after signed aggregation over prompts. The inner
$1/B_\beta$ is an artefact of the frozen pipeline, not a property of the
method: the adapter differentiates a batch-mean loss and the vendored
accumulator then divides by the total item count, so the final eight-prompt
batch carries twice the per-prompt weight of the preceding sixteen-prompt
batches. We report the estimator as implemented, since a uniform
$N^{-1}\sum_i$ would misdescribe the frozen run.
EAP-IG \citep{hanna2024eapig} keeps the same
endpoint displacement and scalarisation but averages gradients over $m=5$
equally spaced right endpoints $x_t=x^{c}+(t/m)(x^{n}-x^{c})$ of the
graph-input path, including the clean endpoint and excluding the corrupt one. For Acronyms, the maximal competing capital changes along the $m=5$ integration path in 493/600 calibration rows, with no exact ties; we retain the frozen EAP-IG estimator unchanged. AtP \citep{kramar2024atpstar} instead takes the absolute value per prompt,
$s^{\mathrm{AtP}}_b=N^{-1}\sum_i\lvert\langle\Delta h_{ib},
\nabla_{h_b}\ell_i|_{n}\rangle\rvert$, and AtP\textsuperscript{*} adds
GradDrop: for each of the $L=12$ layers a further backward pass zeroes
gradients at that layer's attention and MLP outputs while retaining the
residual skip, and
\begin{equation}
s^{\mathrm{AtP}^{*}}_b=\frac{1}{N}\sum_{i}\frac{1}{L-1}\sum_{r=1}^{L}
\bigl\lvert\bigl\langle \Delta h_{ib},\,
\nabla_{h_b}\ell_i\bigr|_{n,\,\mathrm{drop}(r)}\bigr\rangle\bigr\rvert ,
\end{equation}
the own-layer term being exactly zero (verified for $144/144$ candidates on
both tasks), which is why the published $1/(L-1)$ scaling is used.

\paragraph{Fidelity to the published methods.}
EAP and EAP-IG are the authors' own released implementation, run in its
node-attribution mode at a frozen $m=5$, the value used by
\citet{hanna2024eapig}; only the restriction of the exported graph to the
$144$ shared head-output nodes is ours. For AtP, our candidate universe is a
restriction of the paper's AttentionNodes to pre-linear per-head outputs,
contracted over token position; on such nodes AtP\textsuperscript{*} coincides
with AtP+GradDrop, since the QK fix is defined only for query and key nodes,
so no correction is omitted. Our headline runs use the noising direction and
clean-basepoint gradients of \citet{kramar2024atpstar}; the clean-minus-corrupt,
corrupt-basepoint variant is reported separately as a post-hoc robustness
analysis, matching the denoising direction that paper leaves to future work.
It was frozen before its own held-out evaluation and does not replace the
headline selections.

\paragraph{What Espalier retains, and what the comparison shows.}
Each baseline reduces a candidate to one scalar and takes the first $k$
elements of a fixed descending ranking, so its budgets are nested prefixes and
no term couples two candidates. Espalier keeps each candidate as a column
$c_b\in\mathbb{R}^{600}$ of the contribution matrix, sets $d=\sum_b c_b$, and
scores a \emph{set} through the defect $\delta(S)$ of
Equation~\eqref{eq:defect}, whose expanded numerator retains every
pairwise $\langle c_b,c_{b'}\rangle$; deletion costs are consequently
state-dependent under IOI backward elimination, and the Acronym frontier
solves each cardinality independently. The matched-budget experiment therefore
compares complete discovery procedures, varying gradient basepoint and
direction, the placement of the absolute value, prompt weighting, and search
together. We do not attribute any performance difference to cross-candidate
geometry alone: the full-versus-diagonal control of
Section~\ref{sec:geometry}, which changes only the model-free objective
on a shared cache, is the clean isolation of that factor.

\section{Additional matched-budget results and robustness checks}
\label{app:matched-budget}

\paragraph{Exact matched-budget results.}
Table~\ref{tab:matched-budget-exact} gives the values underlying
Figure~1. Each entry reports held-out finite direct-mediation defect
$M_R(S,1)$ followed by aggregate model distance $D$; lower is better for
both. Confidence intervals in the main text use 2,000 paired bootstrap
resamples. IOI resamples the 600 held-out prompts, while Acronyms resamples
the 200 held-out base examples as clusters, retaining all three
letter-position rows.

\begin{table}[h]
\centering
\scriptsize
\caption{\textbf{Exact matched-budget results.}
Each cell is $M_R(S,1)\,/\,D$.}
\label{tab:matched-budget-exact}
\resizebox{\textwidth}{!}{
\begin{tabular}{llccccc}
\toprule
Task & $k$ & Espalier & EAP & EAP-IG & AtP & AtP* \\
\midrule
\multirow{7}{*}{IOI}
& 15 & .078629/.008596 & .266223/.232023 & .127590/.045920 & .115542/.067990 & .115542/.067990 \\
& 20 & .052322/.019101 & .214940/.174731 & .129864/.075046 & .079316/.021044 & .079316/.021044 \\
& 26 & .027076/.006418 & .309433/.291258 & .091701/.059487 & .066956/.026498 & .056428/.004825 \\
& 30 & .016155/.002271 & .065111/.038926 & .099172/.075962 & .045806/.008587 & .045806/.008587 \\
& 40 & .009928/.002782 & .038576/.008768 & .059900/.020778 & .040249/.021320 & .040249/.021320 \\
& 60 & .004226/.000149 & .029025/.023007 & .035738/.009429 & .019769/.006241 & .014408/.004898 \\
& 80 & .002052/.000029 & .017960/.014246 & .010228/.001014 & .013176/.000614 & .012968/.000188 \\
\midrule
\multirow{7}{*}{Acronyms}
& 8  & .132982/.023043 & .240640/.138991 & .252862/.160274 & .132982/.023043 & .155884/.081326 \\
& 15 & .110485/.030097 & .160872/.073156 & .160482/.048356 & .136048/.071596 & .136048/.071596 \\
& 20 & .098713/.021128 & .167055/.071654 & .110779/.037101 & .114916/.046874 & .114916/.046874 \\
& 30 & .076893/.012623 & .151780/.054946 & .096192/.017256 & .100349/.045004 & .095979/.040266 \\
& 40 & .059661/.015300 & .072361/.021481 & .075785/.000691 & .083167/.035475 & .084416/.033410 \\
& 60 & .036515/.010131 & .054146/.014709 & .054280/.002847 & .062618/.018770 & .057364/.015525 \\
& 80 & .028133/.008225 & .042874/.009127 & .047064/.001626 & .042507/.016461 & .039761/.013730 \\
\bottomrule
\end{tabular}}
\end{table}

The promptwise and aggregate criteria need not rank interfaces identically.
For finite direct mediation, Espalier is lower than EAP, EAP-IG, and AtP*
at all 14 task--budget comparisons and lower than AtP in 13/14, with the
Acronym $k=8$ sets identical. The paired finite-RMS intervals for
baseline-minus-Espalier are strictly positive in every non-identical
primary comparison. By contrast, $D$ admits several reversals: notably,
AtP* has a lower IOI point estimate at $k=26$, although its paired
95\% interval against Espalier includes zero, while EAP-IG is lower at
Acronym $k=40,60,80$.

\paragraph{Direction-matched AtP and AtP*.}
Because the canonical AtP/AtP* runs use the usual noising direction whereas
our evaluator restores corrupt activations toward clean, we additionally
performed a post-hoc direction-matched robustness check using
clean-minus-corrupt displacements and corrupt-basepoint gradients, leaving
the task, prompts, score, candidate nodes, budgets, aggregation, GradDrop,
and held-out evaluator unchanged. Espalier retains the lower finite-RMS
point estimate against both direction-matched AtP and AtP* at all
14 task--budget comparisons. Paired 95\% intervals favour Espalier in
13/14 comparisons for each method; the sole unresolved cell is Acronym
$k=15$, where the difference is $0.003936$ with
95\% CI $[-0.002450,\,0.010406]$.

This robustness check does not make the aggregate criterion equivalent to
the promptwise one. Direction-matched AtP* attains lower point-estimate
$D$ at IOI $k=26$ and Acronym $k=60,80$; only the Acronym $k=80$
comparison has a paired interval excluding zero in AtP*'s favour
($-0.006557$, 95\% CI $[-0.009997,-0.002072]$).
Thus the matched-direction control preserves the primary finite-mediation
result while again showing that promptwise defect and aggregate recovered
effect are distinct evaluation criteria.

\section{Standalone mean-ablation sufficiency}
\label{app:mean-ablation}

We report intact-score retention, the mean task score under
ablation relative to the intact model, and, since that aggregate can exceed one
through overshoot, take as the primary error measure
\begin{equation}
    E_{\mathrm{stand}}(S)
    =
    \sqrt{
        \frac{\sum_i \left(s_i^{S} - s_i^{\mathrm{intact}}\right)^2}
             {\sum_i \left(s_i^{\mathrm{intact}}\right)^2 + \epsilon}
    }.
    \label{eq:standalone-rms}
\end{equation}

\paragraph{The two reference distributions.}
A standalone assay is fixed only once its reference distribution is fixed, and
ours are not constructed alike on the two tasks. For IOI, omitted heads are
replaced by frozen genuine-ABC means, computed on a separate prompt set in which
all three names are distinct and conditioned on template and length ($48$ keys).
For Acronyms, omitted heads are replaced by position-conditioned means from the
task's all-corruption reference, which reuses the $600$ held-out clean prompts
under the same corruption family that defines the mediation contrast
(Appendix~\ref{app:reconstruction}). The Acronym reference therefore sits close
to the mediation basepoint, while the IOI reference is drawn from a different
counterfactual family. Neither construction is wrong, but they are not the same
measurement, and the experiments below quantify what that difference is worth.
Absolute severity is not the axis that distinguishes them: mean-ablating every
eligible head gives $E_{\mathrm{stand}}=1.048$ (retention $-0.012$) on IOI and
$E_{\mathrm{stand}}=1.212$ on Acronyms, so the Acronym reference is if anything
the more destructive of the two.

\paragraph{Named-selector results.}
At published-circuit cardinality, the frozen matched-budget interfaces already
show substantial disagreement between the two criteria. Table~\ref{tab:standalone-sufficiency}
reports standalone mean-ablation sufficiency for the five selectors and the
published circuits used as external references.

\begin{table}[t]
\centering
\small
\caption{
\textbf{Standalone mean-ablation sufficiency.}
Frozen matched-budget interfaces under task-specific standalone mean ablation.
Retention is relative to the intact model ($1$ ideal); $E_{\mathrm{stand}}$ is
normalised promptwise RMS error (lower is better). Coverage is the number of
published families (IOI) or groups (Acronyms) represented, from
Table~\ref{tab:published-overlap}. Ranks are within the five selectors; published
circuits are external references and their direct-mediation records come from a
separate frozen population. IOI values use the evaluation population matched to
the direct-mediation records and the genuine-ABC reference; Wang-26 uses neither,
so its row is cross-population. $\dagger$ Espalier and AtP select the identical
eight-head set on Acronyms.
}
\label{tab:standalone-sufficiency}
\begin{tabular}{llcccc}
\toprule
Task & Method & Coverage & Retention & $E_{\mathrm{stand}}\downarrow$
& Rank (direct $\to$ standalone) \\
\midrule
\multirow{6}{*}{IOI, $k=26$}
    & Espalier    & 4/7 & 0.172 & 0.810 & $1 \to 5$ \\
    & EAP         & 5/7 & 0.274 & 0.724 & $5 \to 3$ \\
    & AtP         & 6/7 & 0.343 & 0.663 & $3 \to 1$ \\
    & AtP*        & 6/7 & 0.336 & 0.669 & $2 \to 2$ \\
    & EAP-IG      & 6/7 & 0.258 & 0.742 & $4 \to 4$ \\
    & Wang-26     & 7/7 & 0.750 & 0.315 & --- \\
\midrule
\multirow{6}{*}{Acronyms, $k=8$}
    & Espalier$^\dagger$ & 2/3 & 0.834 & 0.514 & $1.5 \to 2.5$ \\
    & AtP$^\dagger$      & 2/3 & 0.834 & 0.514 & $1.5 \to 2.5$ \\
    & EAP         & 2/3 & 0.740 & 0.526 & $4 \to 4$ \\
    & AtP*        & 2/3 & 0.778 & 0.528 & $3 \to 5$ \\
    & EAP-IG      & 3/3 & 0.869 & 0.467 & $5 \to 1$ \\
    & Published-8 & 3/3 & 1.080 & 0.405 & --- \\
\bottomrule
\end{tabular}
\end{table}

Across the five selectors, rank correlation between direct-mediation defect and
$E_{\mathrm{stand}}$ is $\rho=-0.20$ on IOI and $\rho=-0.16$ on Acronyms.
These five-point summaries are descriptive only: the more informative ordering
analysis uses the larger frozen interface populations below.

\paragraph{An expanded fixed-cardinality population.}
Five selector anchors are too few to estimate ordering agreement. We therefore
generated additional interfaces at the same cardinality by sampling $m$ heads
from a deduplicated anchor and replacing them with $m$ heads drawn from
$\mathcal{B}_R \setminus S_0$, with $m \in \{1,4,8,12\}$ for IOI and
$m \in \{1,2,3,4\}$ for Acronyms. After global deduplication this gives $80$
generated interfaces per task, or $85$ (IOI) and $84$ (Acronyms) including
anchors. The manifest was hashed and frozen before any standalone outcome was
read, no interface was removed after evaluation, and the primary population
excludes the anchors so that the statistic is not driven by the five named
procedures. Statistics are Spearman $\rho$, Kendall $\tau_b$ and the pairwise
inversion rate at tie tolerance $10^{-12}$, with $2{,}000$-replicate interface
bootstraps. Because interfaces are generated around shared anchors they are not
independent draws, and the intervals are descriptive rather than inferential.
The IOI standalone records were re-evaluated on the population matched to the
direct-mediation records; that remediation is post hoc, and it moved $\rho$ from
$+0.256$ to $+0.262$, removing a confound that turned out not to matter.

\begin{figure}[t]
    \centering
    \includegraphics[width=\linewidth]{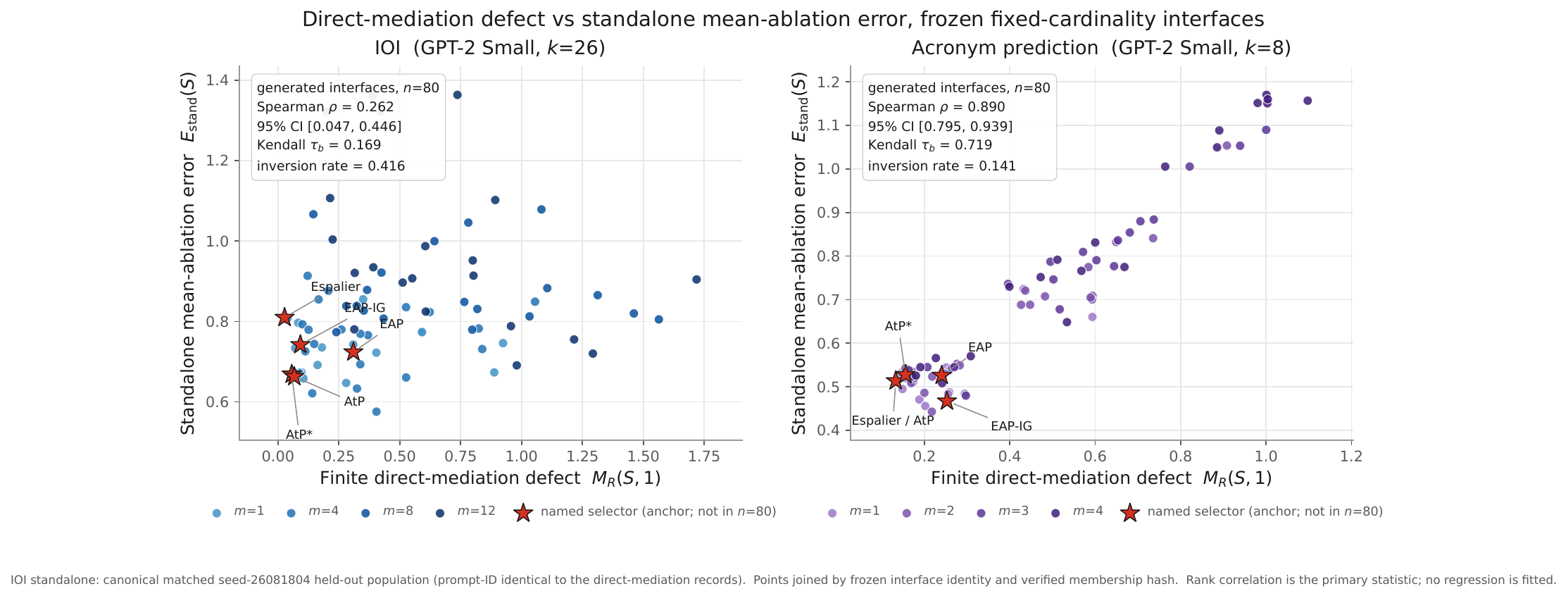}
    \caption{\textbf{Direct-mediation defect against standalone mean-ablation
    error.} Frozen fixed-cardinality interfaces, $n=80$ generated per task,
    coloured by swap distance $m$; the five named selectors are shown as anchors
    and are not included in the statistic. IOI uses the genuine-ABC reference
    and the matched evaluation population. Axis ranges differ between panels and
    $m$ spans different ranges on the two tasks. The Acronym panel separates
    visibly by $m$, so part of its rank agreement reflects the perturbation
    ladder rather than the assays alone.}
    \label{fig:estimand-divergence-scatter}
\end{figure}

\paragraph{Reference provenance changes the size of the disagreement on IOI.}
We then varied the reference alone, holding every membership, prompt,
direct-mediation record and evaluator fixed. For IOI we built means from the
same ABB$\leftrightarrow$BAA contrast that defines the mediation assay; for
Acronyms we built a deliberately off-distribution component-mosaic reference.
Table~\ref{tab:reference-provenance} gives the four cells. On IOI the change
raises $\rho$ by $\Delta\rho = +0.318$ (95\% CI $[0.113, 0.514]$) and lowers the
inversion rate by $0.131$ ($[0.057, 0.200]$), and it moves the standalone scale
sharply: median $E_{\mathrm{stand}}$ from $0.806$ to $0.325$ and median
intact-score retention from $0.198$ to $0.938$, with a maximum of $1.757$. The
same frozen interfaces therefore move from retaining a fifth of the task score
to retaining nearly all of it on the reference choice alone, which is a concrete
instance of the specification sensitivity of faithfulness metrics reported by
\citet{miller2024faithfulness}. Rank disagreement nonetheless survives: $28.4\%$
of interface pairs still invert under the more favourable reference.

\begin{table}[t]
\centering
\small
\setlength{\tabcolsep}{4pt}
\caption{\textbf{Ordering agreement under two standalone references per task.}
Generated interfaces only, $n=80$ per cell. ``Mediation-derived'' means built
from the same ABB$\leftrightarrow$BAA contrast that defines the IOI mediation
assay; ``mosaic'' is the deliberately off-distribution Acronym construction.
The last column gives median $E_{\mathrm{stand}}$ and median retention. Inversion rate is the fraction of
orderable interface pairs whose preferred member changes between the two assays.
Medians are over the same $80$ interfaces; Kendall $\tau_b$ is $0.432$, $0.169$, $0.719$ and $0.744$ in row order. The reference is the only thing that
differs within a task: memberships, prompts, direct-mediation records and
evaluator are identical down each column pair.}
\label{tab:reference-provenance}
\begin{tabular}{llcccc}
\toprule
Task & Reference & $\rho$ & 95\% CI & Inversion & $E_{\mathrm{stand}}$ / ret. \\
\midrule
\multirow{2}{*}{IOI, $k=26$}
 & mediation-derived & $+0.580$ & $[0.379,0.739]$ & $0.284$ & $0.325$ / $0.938$ \\
 & genuine-ABC                     & $+0.262$ & $[0.047,0.446]$ & $0.416$ & $0.806$ / $0.198$ \\
\midrule
\multirow{2}{*}{Acronyms, $k=8$}
 & all-corruption                  & $+0.890$ & $[0.809,0.938]$ & $0.141$ & $0.669$ / $0.510$ \\
 & mosaic            & $+0.901$ & $[0.819,0.947]$ & $0.128$ & $0.670$ / $0.502$ \\
\bottomrule
\end{tabular}
\end{table}

\paragraph{The Acronym manipulation is not informative.}
Agreement on Acronyms did not fall under the off-distribution reference; it rose
very slightly, from $\rho=0.890$ to $0.901$, with inversions falling from
$0.141$ to $0.128$. We do not read this as evidence that Acronym ordering is
reference-invariant, because the construction also left the outcome distribution
essentially unchanged: median $E_{\mathrm{stand}}$ moved from $0.669$ to
$0.670$ and median retention from $0.510$ to $0.502$, against shifts of $60\%$
and a factor of nearly five in the IOI arm. A manipulation that does not move
the assay cannot test whether the assay's ordering depends on the reference.
Whether Acronym ordering is genuinely robust, or the mosaic reference simply
remained close to the all-corruption reference in activation space, is not
resolvable from these artefacts, since no held-out activation cache was
retained. The whole reference experiment is post hoc, and one alternative
construction per task is a weak design; we report it as a bound on how much of
Section~\ref{sec:abc} is attributable to specification, not as an explanation of
the difference between the two tasks, which two tasks cannot identify.

\paragraph{Structural correlates.}
Standalone sufficiency covaries with the number of published functional families
an interface represents: Spearman $\rho$ between coverage and
$E_{\mathrm{stand}}$ is $-0.82$ (IOI) and $-0.84$ (Acronyms) across all rows,
$-0.67$ and $-0.73$ across selectors alone. Every Acronym $3/3$ interface beats
every $2/3$ interface under both summaries; on IOI the grouping is imperfect,
with EAP-IG at $6/7$ worse than EAP at $5/7$ by $0.018$ in $E_{\mathrm{stand}}$.
On IOI coverage separates interfaces that head overlap cannot: Espalier, EAP-IG,
AtP and AtP* each recover $17/26$ Wang heads at identical Jaccard $0.486$, so
overlap has zero rank correlation with $E_{\mathrm{stand}}$, yet their retention
spans $0.172$ to $0.343$. This does not generalise. On Acronyms overlap
correlates at $\rho=-0.89$, more strongly than coverage, and depth is weaker
than either ($\rho=0.40$ and $0.68$ between mean selected-head layer and
$E_{\mathrm{stand}}$), with Espalier's downstream concentration pronounced on
IOI but not on Acronyms, where AtP selects the same set and AtP* sits deeper.
Over the generated population the same pattern holds: on IOI the number of
published heads covered correlates $-0.53$ with $M_R(S,1)$ and $-0.64$ with
$E_{\mathrm{stand}}$, while the number of families covered correlates $+0.14$
and $-0.28$. With at most six selector rows per task, mutually correlated
descriptors, and no frozen family map for Acronyms, we report all of these as
descriptive associations against an external structural map rather than as
explanations, and we did not recompute them under the alternative references.

\section{Structural comparison with published circuits}
\label{app:circuit-comparison}

The preceding experiments evaluate interfaces by causal fidelity rather
than agreement with previously published circuits. We therefore ask whether
the low-defect interfaces selected by Espalier remain mechanistically
recognisable, or whether improved faithfulness is obtained by abandoning
known task structure. We compare matched-budget selections against published
circuits for both IOI and Acronyms. These circuits are used only as
\emph{external structural references}: overlap with a published circuit is
not an optimisation target and need not coincide with causal faithfulness
under our intervention.

\paragraph{IOI.}
At $k=26$, we compare Espalier and other established gradient-based selectors against the
26-head IOI circuit of Wang et al. Espalier ties the highest head overlap ($17/26$, Jaccard $0.486$) while spanning the fewest Wang families ($4/7$). Additionally, despite substantial overlap across methods, structural similarity does not track finite causal fidelity exactly: methods with comparable or greater Wang overlap can nevertheless have substantially larger held-out direct-mediation defect. Thus Espalier's lower causal error is not explained simply by reproducing the published circuit more faithfully.

\paragraph{Acronyms.}
We repeat the same analysis at $k=8$ using the published eight-head Acronym
circuit \citep{garciacarrasco2024acronyms} as an external reference. Espalier recovers 5/8 published heads (Jaccard 0.455).
As in IOI, the purpose of this comparison is not to identify the selector with maximal published-circuit overlap, but to test whether improved causal fidelity produces structurally implausible interfaces. The observed overlap
shows that Espalier remains substantially anchored to previously identified
task structure while selecting a different combination of heads.

\begin{table}[t]
\centering
\caption{\textbf{Structural overlap with published circuits.}
All methods are compared at the published circuit cardinality for each
task. Jaccard similarity measures set overlap with the corresponding
published circuit. Published-circuit agreement is an external structural
reference and is not used during selection.}
\label{tab:published-overlap}

\begin{tabular}{llccc}
\toprule
Task & Selector & Published heads & Jaccard & Families / groups \\
\midrule
IOI ($k=26$)
    & Espalier & 17/26 & 0.486 & 4/7 \\
    & EAP      & 15/26 & 0.405 & 5/7 \\
    & EAP-IG   & 17/26 & 0.486 & 6/7 \\
    & AtP      & 17/26 & 0.486 & 6/7 \\
    & AtP*     & 17/26 & 0.486 & 6/7 \\
\midrule
Acronyms ($k=8$)
    & Espalier & 5/8 & 0.455 & 2/3 \\
    & EAP      & 4/8 & 0.333 & 2/3 \\
    & EAP-IG   & 5/8 & 0.455 & 3/3 \\
    & AtP      & 5/8 & 0.455 & 2/3 \\
    & AtP*     & 4/8 & 0.333 & 2/3 \\
\bottomrule
\end{tabular}
\end{table}

\begin{figure}[t]
    \centering
    \includegraphics[width=\linewidth]{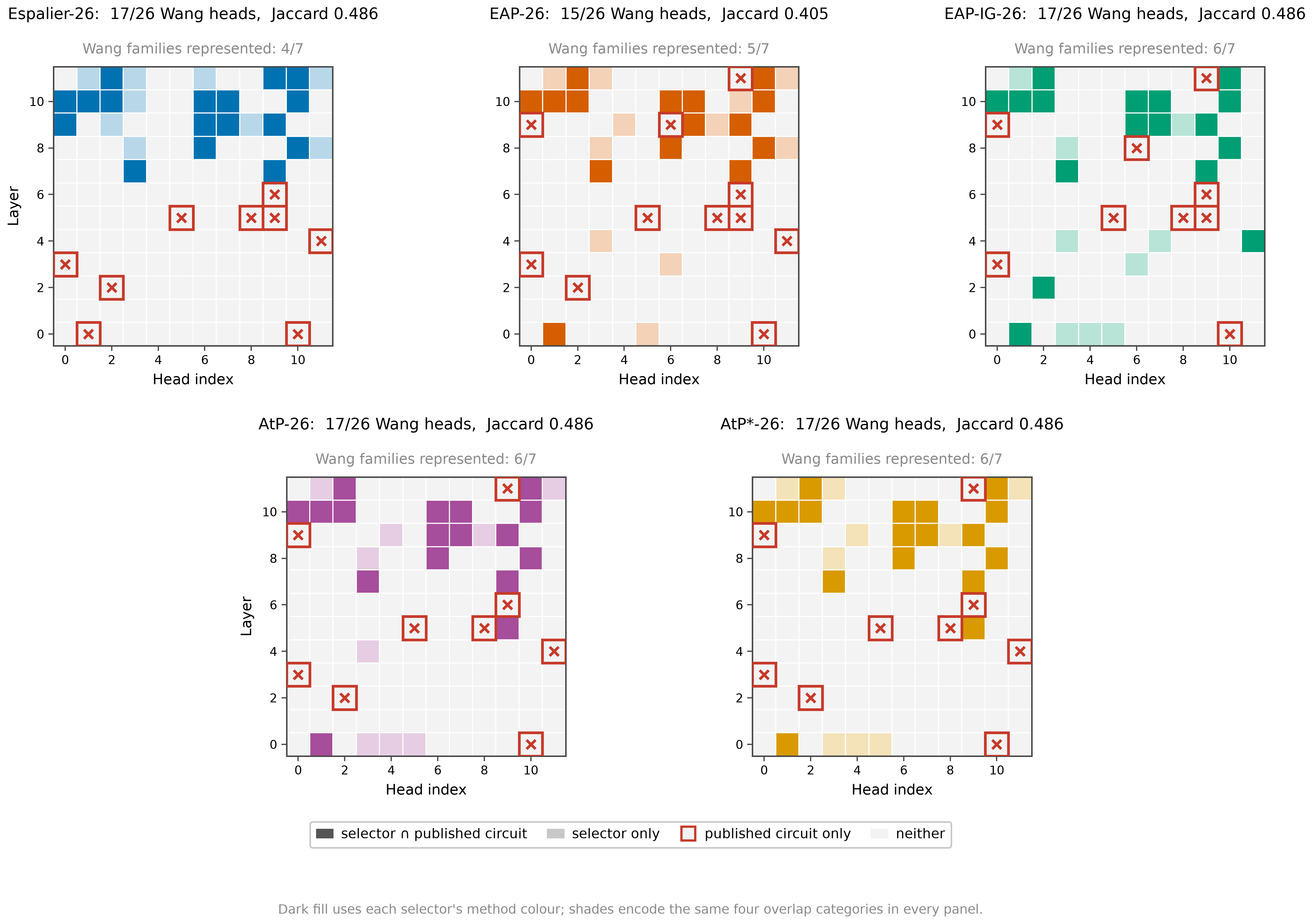}
    \includegraphics[width=\linewidth]{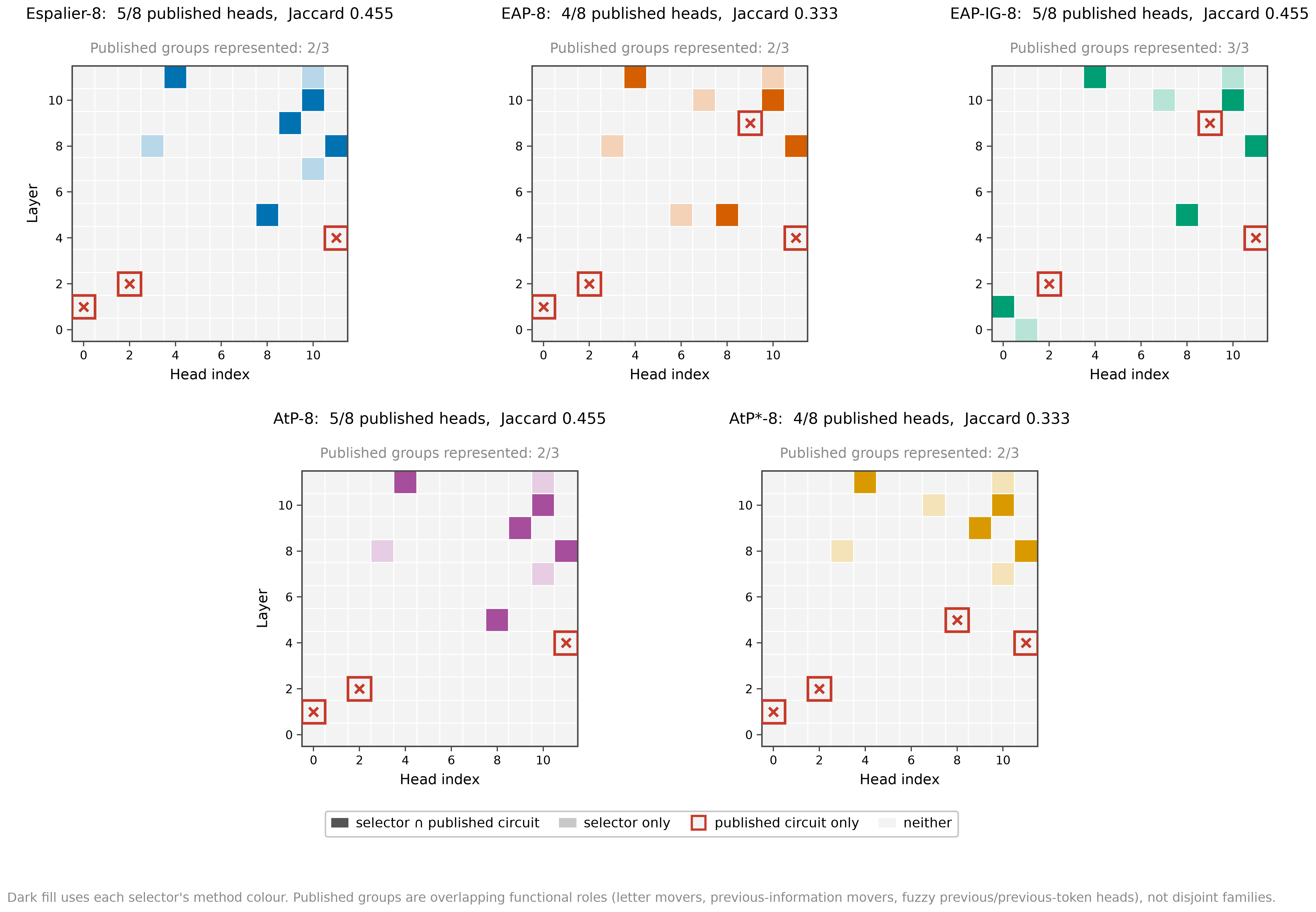}
    \caption{\textbf{Matched structural comparison against published circuits.} Top: Layer/head overlap of the frozen 26-head Espalier, EAP, EAP-IG, AtP, and AtP* selections compared to the published 26-head Wang reference. Bottom: overlap of the frozen 8-head selections compared to   the published 8-head Acronym reference.}
    \label{fig:matched-wang-overlap}
\end{figure}

Taken together, these comparisons suggest that Espalier's improved held-out causal fidelity does not come from selecting interfaces unrelated to known mechanisms. Its selections retain substantial published structure while differing enough to achieve markedly different causal fidelity under our assay. More broadly, the results also emphasise that agreement with a
published circuit and faithfulness to the model under intervention are distinct evaluation criteria \citep{hanna2024eapig,miller2024faithfulness,mueller2025mib}. A visual comparison of this overlap is given in Figure~\ref{fig:matched-wang-overlap}. Espalier is strongly downstream-concentrated on IOI, but not distinctively so on Acronyms. We therefore treat depth as structural description rather than an explanation of standalone sufficiency. This is consistent with the receiver-relative nature of our assay: a causally faithful downstream interface need not constitute a standalone reconstruction of the upstream mechanism.

\section{Recursive construction}
\label{app:recursion}

Espalier can be applied recursively by treating selected internal inputs
as new receivers. Suppose a selected attention head $h$ is represented
locally by
\[
    A_h:(Q_h,K_h,V_h)\mapsto O_h,
\]
and let $r_{i,O_h}$ denote the downstream task sensitivity arriving at
its output. Reverse-mode differentiation through the head transports this
sensitivity to its input ports:
\begin{equation}
    (r_{i,Q_h},r_{i,K_h},r_{i,V_h})
    =
    DA_h^\top r_{i,O_h}.
    \label{eq:qkv-transport}
\end{equation}
Thus each selected query, key, or value port can itself be treated as a
receiver and analysed using the same construction as
Appendix~\ref{app:formal}: determine its eligible upstream heads, pull the
receiver sensitivity back through the corresponding frozen direct path,
form the promptwise contribution matrix, and select a sparse interface
under the same defect criterion.

Before recursing, we optionally prune the three input ports themselves.
For $p\in\{Q,K,V\}$, define the promptwise port contribution
$c_{i,p}=\langle r_{i,p},v_{i,p}\rangle$ and let
$c_p=(c_{1,p},\ldots,c_{N,p})^\top$. Writing
$d_{\mathrm{port}}=c_Q+c_K+c_V$, a retained port subset
$T\subseteq\{Q,K,V\}$ is scored by
\begin{equation}
    \delta_{\mathrm{port}}(T)
    =
    \sqrt{
    \frac{
        \left\|
        d_{\mathrm{port}}-\sum_{p\in T}c_p
        \right\|_2^2
    }{
        \|d_{\mathrm{port}}\|_2^2+\epsilon
    }}.
\end{equation}
Because there are only seven nonempty port subsets, this selection can
be performed exactly, choosing the smallest subset satisfying the
prescribed tolerance and breaking ties by lower defect and then a fixed
deterministic ordering.

A recursive receiver is defined together with the tensor and token
positions on which its sensitivity is supported; the corresponding
clean--corrupt perturbation must be taken on the same support. Once a
port is selected, the receiver-level procedure is simply repeated
upstream. Formally, this composition is ordinary reverse-mode
differentiation: if
\[
    H_0\xrightarrow{F_1}H_1\xrightarrow{F_2}H_2,
\]
then
\[
    r_0
    =
    DF_1^\top DF_2^\top r_2.
\]
The present paper does not use recursive transport in its main empirical
benchmarks; we include it only to make explicit how the local
receiver-relative construction extends to recursive circuit discovery.

\section{Selection stability, amortisation, and compute}
\label{app:amortisation}

This appendix addresses three questions left open by the matched-budget
benchmark of Section~\ref{sec:benchmark}: whether Espalier selects a similar
interface when the calibration sample changes, which model-dependent
quantities are computed once and reused, and what the five selectors actually
cost. Following the audit discipline of Appendix~\ref{app:reconstruction},
every result below was reconstructed from frozen artefacts wherever
reconstruction was exact; the single exception --- two stability memberships
with no frozen held-out record --- is disclosed in
Appendix~\ref{app:amortisation-disclosure}. Inputs are SHA-256 recorded, and
no frozen artifact was modified.

\subsection{Selection stability}
\label{app:stability}

\paragraph{The resampling is exact and model-free.}
Both frozen contribution matrices store the promptwise objects
$C_R\in\mathbb{R}^{600\times 144}$ and $d_R\in\mathbb{R}^{600}$ with
$d_R = C_R\mathbf{1}$ to numerical tolerance (verified below $10^{-10}$
maximum absolute error). The interface defect $\delta_R(S)$ of
Equation~\eqref{eq:defect} depends on the calibration sample only
through the rows of $C_R$ and $d_R$, so reaggregating a resampled multiset of
rows is algebraically identical to recomputing the frozen first-order
objective on that sample. Bootstrap stability therefore requires no GPT-2
forward or backward passes, and none were used: the entire stability
experiment is a reaggregation of the frozen cache.

\paragraph{Protocol.}
For each task independently we draw $10$ bootstrap samples of $600$
calibration rows with replacement, under deterministic seeds $0,\dots,9$, and
rerun the frozen selector on each. Selector code, hyperparameters, candidate
universe, and budget are those of the primary result: IOI reuses feasible
backward elimination at $\tau=0.10$ and reads the $k=26$ checkpoint from the
resulting path; Acronyms reuses the full-joint fixed-cardinality beam with
one-swap variable-neighbourhood descent at $k=8$. This task-specific
distinction is not a choice made here --- it is what reproduces the frozen
primary interfaces exactly, and a full-data replay of each selector recovers
the primary canonical membership hash on both tasks. Selection reads no
held-out quantity, and resampling draws only from the calibration population.
The resampling unit is the cached calibration prediction row; for Acronyms
this is the row, not the base-example cluster used by the held-out uncertainty
analyses of Section~\ref{sec:benchmark}, so the two should not be read as
the same resampling scheme.

\paragraph{Set stability.}
Table~\ref{tab:stability} reports the outcome. Ten IOI replicates produce
three distinct interfaces and ten Acronym replicates produce four. Mean
Jaccard to the primary interface is $0.956$ on IOI --- a mean overlap of
roughly $25$ of $26$ heads --- and $0.898$ on Acronyms, roughly $7.6$ of $8$.
Mean pairwise Jaccard among replicates is slightly lower than Jaccard to the
primary on both tasks ($0.947$ and $0.814$), as expected when the full-data
solution sits near the centre of the resampled solutions. The IOI modal
frequency of $0.40$ is a tie between several hashes attaining the same
maximum; all tied hashes are retained rather than one being selected
arbitrarily. Exact per-seed head lists, canonical hashes, per-head selection
frequencies, layer counts, and coverage of the frozen functional-family maps
are released in \texttt{stability\_memberships.json} and
\texttt{stability\_runs.csv}.

\begin{table}[t]
\centering
\caption{Selection stability under calibration bootstrap resampling
($n=10$ replicates per task, seeds $0$--$9$; resampling is exact and
model-free). Held-out defect is $M_R(S,1)$ on the same $600$ held-out prompts
and evaluator semantics as Section~\ref{sec:benchmark}.}
\label{tab:stability}
\small
\setlength{\tabcolsep}{4pt}
\begin{tabular}{lcccccccc}
\toprule
 &  & Unique & Modal & \multicolumn{2}{c}{Mean Jaccard} & \multicolumn{3}{c}{Held-out $M_R(S,1)$} \\
\cmidrule(lr){5-6}\cmidrule(lr){7-9}
Task & $k$ & sets & freq. & to primary & pairwise & Mean & SD & Range \\
\midrule
IOI      & 26 & 3 & 0.40 & 0.956 & 0.947 & 0.0267 & $3.58{\times}10^{-4}$ & $[0.0262,0.0271]$ \\
Acronyms & 8  & 4 & 0.70 & 0.898 & 0.814 & 0.1348 & $5.44{\times}10^{-3}$ & $[0.1326,0.1503]$ \\
\bottomrule
\end{tabular}
\end{table}

\paragraph{Performance stability.}
Every replicate was scored by joining on canonical membership hash, never on
method or budget label. The primary IOI membership and all four Acronym
memberships joined existing frozen promptwise evaluator records; only two
genuinely new IOI hashes required evaluation, and CMD is reconstructed from
the same promptwise records as
$\lvert 1-\sum_i s_i(S)/\sum_i s_i(\mathrm{full})\rvert$ and reported as
secondary. On IOI, held-out defect has sample SD $3.58\times10^{-4}$ over a
range of $9.15\times10^{-4}$, against a primary value of $0.027$: membership
variation of one or two heads is causally immaterial at this budget. On
Acronyms the picture is qualified. Nine of ten replicates fall within
$2.03\times10^{-3}$ of one another ($0.1326$ to $0.1347$), but seed $3$ ---
the lowest-overlap replicate --- reaches $0.1503$, some $1.56\times10^{-2}$
above the next-largest value, and it alone accounts for the reported SD.
Descriptive Spearman correlations between Jaccard-to-primary and held-out
defect are $0.913$ (IOI) and $-0.479$ (Acronyms); we attach no $p$-values to
$n=10$ and do not treat either sign as established.

\paragraph{Interpretation.}
The exact selected membership varies under calibration resampling on both
tasks, while intervention-level performance is tightly stable on IOI and for
nine of ten Acronym replicates. We do not report this as uniform stability:
the tenth Acronym replicate demonstrates that at $k=8$, where a single head is
an eighth of the interface, membership variation can produce a material change
in finite defect. Two limits should be read with the table. First, this is
descriptive evidence over the frozen calibration populations of these two
tasks; it does not establish invariance of the selector under a new
data-generating distribution. Second, functional-family coverage is computed
against already-frozen post hoc reference maps and is not part of any
selection objective.

\subsection{Amortisation}
\label{app:amortisation-graph}

\paragraph{What is computed once.}
The model-dependent stage is a single pass over the calibration batches:
clean and corrupt head-output activations, and one differentiable direct-path
pass from the corrupt basepoint yielding one VJP per sequence-homogeneous
batch. The promptwise dot products of those two objects are the frozen
contribution cache $(C_R, d_R)$. Everything downstream of that cache ---
the joint objective, the Gram geometry, deletion and retention decisions, the
threshold rule, and the geometry controls --- is a function of $C_R$ and
$d_R$ alone and touches no model parameters.

\paragraph{What is reused across budgets, and what is not.}
For IOI, one feasible backward-elimination run produces a nested path, and
every reported budget is a checkpoint on it; requesting another $k$ or another
$\tau$ is a lookup. For Acronyms the same contribution cache supplies every
full-geometry fixed-cardinality solve, but the resulting memberships are
produced by independent constrained optimisations and we do not claim they are
nested. The distinction matters for what a new budget costs in CPU time, not
for what it costs in model calls.

\paragraph{Marginal cost of another budget.}
The marginal model-call count for another budget is zero for every audited
method, verified against code and frozen outputs rather than asserted. For
IOI Espalier, extracting a further checkpoint from the frozen path is a
lookup; the entire frozen root path took $0.208$\,s of post-cache CPU time.
For Acronyms Espalier, a previously unmaterialised fixed-$k$ point may require
fresh beam and VND work despite requiring no new forward or backward pass; the
frozen all-budget cache-selection phase took $212.6$\,s, dominated by the
fixed-cardinality beam. A separate and earlier threshold-selection diagnostic
makes the same point at larger scale: $1{,}000$ resamples evaluating
$10{,}332{,}230$ candidate subsets completed in $203.5$\,s
($0.204$\,s per resample) with zero forwards, zero model-scale VJPs, and zero
local-head VJPs. Its $\$0.0334$ of allocated T4 time is machine rental during
CPU work, not a charge incurred by model inference, and it is distinct from
the ten-replicate stability analysis above.

\paragraph{Geometry control.}
The diagonal control of Section~\ref{sec:geometry} consumes exactly the
same $C_R$ and ranks columns by squared norm. It performs no model call and
changes only the model-free subset objective, which is what makes it a clean
isolation of the cross-candidate geometry rather than a second attribution
method.

\paragraph{Recursion is not free.}
Root-level caches do not amortise recursive discovery. Pulling back a new
$Q$/$K$/$V$ receiver request and constructing its receiver-specific
contribution matrix require receiver-specific model computation, as
Appendix~\ref{app:recursion} describes. Once that receiver cache exists, its
selection, thresholds, and geometry controls are model-free exactly as at the
root. The recursive procedure is therefore amortised \emph{per receiver},
not amortised in total after one root computation.

\paragraph{Baseline amortisation.}
Stating this accurately matters, because amortisation across budgets is only a
comparative advantage if the baselines lack it --- and they do not. EAP
performs $3$ forwards and $1$ backward per main batch (corrupt activation
caching, a clean reference, a clean gradient pass). EAP-IG at the frozen
$m=5$ performs $7$ forwards and $5$ backwards: the two reference passes plus
five interpolated gradient passes. AtP performs two forward streams and one
ordinary backward per batch. AtP\textsuperscript{*} reuses the same two
forward streams and performs $1$ ordinary plus $12$ layer-drop GradDrop
backwards, i.e.\ $13$ backwards per batch. All four produce a single score
ranking that is top-$k$ sliced for every reported budget, so all four also
require zero additional model calls per new budget. The honest statement is
therefore that the methods differ in the number and structure of passes needed
to construct their frozen attribution cache, and that after caching, budget
selection is model-free for all five.

\subsection{Normalised compute accounting}
\label{app:compute}

Table~\ref{tab:compute} gives the accounting. Pass counts are primary;
wall-clock and cost are supplementary and are not cross-method comparable
where noted. All runs are GPT-2 Small on a single NVIDIA Tesla T4 with the
software environment recorded in Appendix~\ref{app:reconstruction}. The two
alternative-reference cells of Appendix~\ref{app:mean-ablation} are not in
Table~\ref{tab:compute}: reference construction and both new evaluations
together used five model loads and $9{,}378$ forward batches, of which the
Acronym cell accounts for $245.5$ T4 GPU-seconds. The IOI cell ran on CPU, and
its cost is not recoverable from the frozen billing metadata; we do not
estimate it.
\begin{table}[t]
\centering
\caption{Normalised compute accounting. Fwd/Bwd are passes per calibration
batch. Calibration time is model-dependent; post-cache time is model-free CPU
work. ``Budgets'' is the number of reported budgets served by one cache.
Times marked $\dagger$ are shared per-task jobs and $\ddagger$ a shared
two-task job; neither may be summed across the rows that share it. $\ast$ is
Tier-0 end-to-end, an upper bound rather than an extraction timer.}
\label{tab:compute}
\small
\setlength{\tabcolsep}{5pt}
\begin{tabular}{llccrrcc}
\toprule
 &  & Fwd & Bwd & Calib. & Post-cache & Budgets & Extra calls \\
Task & Method & /batch & /batch & (s) & (s) & /cache & /new $k$ \\
\midrule
IOI      & Espalier                & 3 & 1  & NA                & 0.208 & 7 & 0 \\
IOI      & EAP                     & 3 & 1  & $106.3^{\dagger}$ & NA    & 7 & 0 \\
IOI      & EAP-IG ($m{=}5$)        & 7 & 5  & $106.3^{\dagger}$ & NA    & 7 & 0 \\
IOI      & AtP                     & 2 & 1  & $\ddagger$        & NA    & 7 & 0 \\
IOI      & AtP\textsuperscript{*}  & 2 & 13 & $\ddagger$        & NA    & 7 & 0 \\
\midrule
Acronyms & Espalier                & 3 & 1  & $98.2^{\ast}$     & 212.6 & 7 & 0 \\
Acronyms & EAP                     & 3 & 1  & $77.1^{\dagger}$  & NA    & 7 & 0 \\
Acronyms & EAP-IG ($m{=}5$)        & 7 & 5  & $77.1^{\dagger}$  & NA    & 7 & 0 \\
Acronyms & AtP                     & 2 & 1  & $\ddagger$        & NA    & 7 & 0 \\
Acronyms & AtP\textsuperscript{*}  & 2 & 13 & $\ddagger$        & NA    & 7 & 0 \\
\bottomrule
\end{tabular}
\end{table}

\paragraph{Reading the table.}
Four qualifications are load-bearing. (i) The EAP and EAP-IG figure is a
single per-task job that also contains three shared one-batch diagnostics; it
is the cost of producing both attributions, not of either separately, and the
same number appearing twice must not be added. (ii) AtP and
AtP\textsuperscript{*} were produced together in one job spanning both tasks
($\ddagger$), so no per-task, per-method wall-clock exists for them; their
pass counts are exact and their times are not separable. (iii) IOI Espalier
root-only calibration time is \texttt{NA} because it was not isolated within
the recursive discovery job that produced it; the Acronym figure marked
$\ast$ is Tier-0 end-to-end rather than a pure extraction timer, so it is an
upper bound on the extraction cost, not a measurement of it. (iv) Peak GPU
memory was not captured on any run and is not estimated.

\paragraph{What this does and does not license.}
The counts support a precise ordering of model-dependent calibration cost per
batch: Espalier's $3$ forwards and $1$ backward match EAP exactly, and are
strictly below EAP-IG's $7{+}5$ and AtP\textsuperscript{*}'s $2{+}13$. Against
AtP, Espalier uses one additional forward pass and the same single backward,
so it is not the cheapest method audited and we do not claim it is. What the
benchmark of Section~\ref{sec:benchmark} shows is a fidelity advantage at
calibration cost comparable to the cheapest baselines, not a compute
advantage; and because per-method wall-clock cannot be separated from the
shared jobs and peak memory was never recorded, we decline to report a total-
cost ranking in wall-clock or dollars at all. Held-out evaluation is reported
separately and is excluded from these comparisons: its causal semantics are
identical across selectors, while its job cost scales with the number of
distinct memberships evaluated and with set batching, so folding it into any
one method's calibration cost would be a category error.

\subsection{Disclosure: the single model run}
\label{app:amortisation-disclosure}

The stability analysis required one gated model evaluation. After
deduplication, two of the ten IOI memberships had no frozen held-out record
and could not be reconstructed from existing promptwise evaluator outputs;
all other memberships on both tasks joined existing records by hash. We
therefore evaluated those two interfaces under exactly the primary held-out
prompts and evaluator semantics. The run used $604$ forwards and
$43.3$ GPU-seconds, approximately $\$0.0071$ at the frozen accounting rate of
$\$0.000164$ per T4-second. The model parameter hash was identical before and
after evaluation, and replaying the frozen primary interface in the same job
reproduced its recorded finite RMS to $2.08\times10^{-17}$ before the two new
outcomes were read. That primary replay was a validation-only control and
exceeded the stated scope of the model-call justification, which had said
existing memberships would not be re-evaluated; it supplied no scientific
outcome, was not substituted for the existing hash join, and did not increase
the forward count, since set batching was unchanged at two intervention
batches. It is recorded as a scope deviation in the released
\texttt{MODEL\_RUN\_SCOPE\_NOTE.json}. No other model call was made in the
course of this appendix.

\section{Independent reconstruction}
\label{app:reconstruction}

We performed a read-only reconstruction audit of the frozen artefacts used in the
main experiments. The audit is complementary to the experimental specification in
Appendix~\ref{app:experiment-protocol}: there we document how the experiments are defined,
whereas here we test whether the archived prompts, contribution matrices,
selections, and prompt-level evaluation records independently reproduce the
reported results. All extant audited artefacts were SHA-256 hashed, and the
intervention semantics, software environment, prompt splits, and available
generation metadata were recorded in machine-readable form.

\paragraph{Data and provenance.}
Both IOI and Acronym Prediction use 600 calibration and 600 held-out prediction
rows. Canonicalising each example by its exact clean--corrupt token pair gives zero
calibration--held-out overlap on either task. This statement applies to the primary
experimental splits, not universally to auxiliary reference distributions: in the
Acronym standalone assay, the frozen all-corruption reference deliberately reuses
the 600 held-out clean prompts with different corruptions, while the individual IOI
reference prompts cannot be reconstructed from the archived mean tensor. What
this asymmetry is worth for the standalone comparison is measured in
Appendix~\ref{app:mean-ablation}. The reference tensors used by every standalone
cell, including the two alternative references, are hash-identified in the
released materials alongside the promptwise records; the genuine-ABC tensor
could not be re-hashed in this session and its recorded hash was accepted.
We generated hashes for 27 relevant artefacts and independently validated all
8 existing integrity manifests. Explicit freeze records establish
selection-before-held-out-evaluation chronology for the prospective comparisons
reported in the paper. The archived environment records GPT-2 Small,
PyTorch~2.13.0+cu130, TransformerLens~3.5.1, and an NVIDIA Tesla T4; the tokeniser revision and the state of the current workspace are not independently recoverable. The exact historical source bytes for the canonical AtP/AtP* implementation and the historical IOI EAP adapter were also not retained. Current implementations reproduce their frozen scores, rankings, and memberships, but we therefore do not claim byte-level reconstruction of those historical source states.

\paragraph{Independent Espalier reconstruction.}
Starting only from the frozen contribution matrices and candidate ordering, we
reimplemented feasible backward elimination independently of the production
selector. For IOI, the audit independently reproduces all 129 accepted deletions of the primary backward-elimination path, ending at $k=15$. For Acronyms, it instead reconstructs the separately frozen $\tau=0.10$ deletion diagnostic (130 deletions, ending at $k=14$), not the primary fixed-$k$ beam/VND selector. Numerical defect discrepancies were below $1.1\times10^{-16}$. As an additional internal consistency check, all $1{,}200$ contribution-matrix rows
satisfied
\[
    d_i = \sum_b c_{ib}
\]
to machine precision. Entry-level recomputation of individual $c_{ib}$ values was
not independently possible from the archived artefacts because the underlying
activation-displacement and pulled-back sensitivity vectors were not retained; we
therefore report this as a limitation rather than treating cached scalar
contributions as independent evidence.

\paragraph{Independent baseline and evaluator reconstruction.}
For EAP, an independent implementation of the documented ranking rule reproduced
the membership hashes for all $14/14$ final task--budget cells. Re-aggregating the
600 raw held-out intervention records in each cell independently reproduced all
$14/14$ reported finite direct-mediation defects within an absolute tolerance of
$10^{-12}$, with maximum discrepancy $8.33\times10^{-17}$. We additionally verified
that every matched-budget cell contains all five selectors at identical cardinality
and on the same held-out prompt population. Source-level checks confirmed the
assay semantics used throughout the paper: the finite direct-mediation evaluator
restores selected heads from cached corrupt to clean activations while omitted
eligible heads remain corrupt, whereas the standalone mean-ablation evaluator
leaves selected heads live and replaces omitted heads by frozen reference means. These checks independently reconstruct the primary IOI deletion path, the frozen Acronym deletion diagnostic, all 14 EAP frontier memberships, and the finite-record aggregations, but not the primary Acronym fixed-$k$ beam/VND search. Full hashes,
environment metadata, prompt-overlap checks, audit tolerances, and machine-readable
reconstruction records accompany the released reproducibility materials. Code and frozen reproducibility artefacts are
available at \url{https://github.com/Espalier-code-release/espalier-reproducibility}.

\section{Related work}
\label{app:related-work}

\paragraph{Circuit discovery and first-order attribution.}
Activation patching and path patching give direct counterfactual tests of
causal effect, replacing an internal activation between a clean and a
corrupted run and reading off the change in output
\citep{vig2020causal,meng2022rome,goldowskydill2023pathpatching,wang2023ioi}.
Because repeated interventions over the $2^{B}$ subsets of a candidate
universe are prohibitive, scalable methods replace them with reusable
first-order estimates of the same patching effects --- EAP, EAP-IG, AtP, and
AtP\textsuperscript{*}
\citep{syed2024eap,hanna2024eapig,nanda2023atp,kramar2024atpstar};
ACDC and Edge Pruning \citep{conmy2023acdc,bhaskar2024edgepruning} instead
search directly over sparse subgraphs under different objectives and search
spaces. \textsc{Espalier} belongs to this same attribution-based family and
is \emph{not} distinguished by the use of gradients: it caches the
gradient-times-displacement contribution of
Equation~\eqref{eq:contribution}, closely related to what all four gradient
baselines estimate. The relevant difference falls afterwards. Those methods
reduce each candidate to a scalar and take a top-$k$ prefix of one fixed
ranking; \textsc{Espalier} retains the signed promptwise contribution vector
$c_b$ and scalarises only once candidate effects have been combined into an
interface, so the objective preserves cross-candidate terms
$\langle c_b, c_{b'}\rangle$ (Section~\ref{sec:interface_defect})
and a candidate's usefulness depends on the rest of the retained set. Because
the matched-budget benchmark compares complete procedures, which also differ
in search, we do not attribute its performance gap to joint geometry alone;
the full-versus-diagonal control of Section~\ref{sec:geometry} isolates
that factor. Published IOI and Acronym circuits
\citep{wang2023ioi,garciacarrasco2024acronyms} are used as external
mechanistic references rather than as optimisation targets
(Appendix~\ref{app:circuit-comparison}).
\paragraph{Circuit faithfulness and competing estimands.}
There is no single agreed notion of what makes a discovered circuit faithful.
\citet{hanna2024eapig} argue that overlap with a published circuit should be
distinguished from causal faithfulness; \citet{miller2024faithfulness} show
that faithfulness metrics are not robust to apparently innocuous
specification choices; and MIB \citep{mueller2025mib} formalises and
benchmarks a reconstructive notion, in the intervention-based testing
tradition of causal scrubbing \citep{chan2022causalscrubbing}. Section~\ref{sec:introduction}
separates two questions that this literature frequently treats as proxies for
one. The reconstructive question asks whether the retained subgraph can
\emph{produce} the behaviour on its own once the surrounding computation is
ablated or replaced by a reference distribution. The direct-mediation
question asks whether the retained interface \emph{transmits} the same
clean--corrupt change in the task-relevant quantity as the complete candidate
interface, under a specified intervention that holds the remaining eligible
computation at its corrupted values. \textsc{Espalier} optimises a
first-order surrogate of the second. Neither question dominates the other:
they are different causal questions, and $M_R(S,1)$ should therefore be read
as a measure of direct-mediation fidelity under a declared intervention, not
as a universal replacement for reconstructive faithfulness. That the two come
apart is an empirical finding here rather than a definitional one. Applied to
$80$ frozen fixed-cardinality interfaces per task, the two assays reorder
$41.6\%$ of interface pairs on IOI and $14.1\%$ on Acronyms ($\rho = +0.26$ and
$+0.89$; Section~\ref{sec:abc}), with \textsc{Espalier} moving from first to
last on IOI and EAP-IG from last to first on Acronyms among the named selectors.
How far they come apart is itself sensitive to how the ablation reference is
built (Appendix~\ref{app:mean-ablation}), which is a direct instance of the
specification sensitivity documented by \citet{miller2024faithfulness}. 
\paragraph{Causal abstraction, identifiability, and intervention relativity.}
Work on causal abstraction gives the vocabulary for what kind of object this
selects. A mechanistic explanation is an alignment between an interpretable
causal model and the network, and it is stated relative to a choice of
variables and of interventions
\citep{geiger2021,geiger2024,geiger2025causal}; such
explanations need not be uniquely identifiable \citep{meloux2025identifiability},
and the counterfactual that defines the effect is itself an ambiguous choice
\citep{mueller2024counterfactuals,mueller2026mediator}. We accordingly position an
\textsc{Espalier} output as a sparse causal interface relative to a specified
intervention family, not as a recovery of the network's unique mechanistic
decomposition. The discovered object depends jointly on the task score, the
clean--corrupt contrast, the candidate representation, the intervention
semantics, and the receiver; changing any of these can change what is
selected. Section~\ref{sec:abc} shows this is not a caveat: changing only the intervention, from direct mediation to
standalone mean ablation, or only the reference distribution that the standalone
intervention ablates to, substantially reorders the same frozen interfaces, so
causal-interface quality is intervention-relative in practice. \textsc{Espalier} therefore contributes neither a claim to
identify the model's unique ``true circuit'' nor a universal
circuit-faithfulness metric, but a scalable way to select sparse interfaces
that preserve a specified counterfactual effect. 

\end{document}